\documentclass{article}
\usepackage{iclr2027_conference,times}
\iclrfinalcopy
\PassOptionsToPackage{hyphens}{url}
\usepackage{hyperref}
\usepackage{graphicx}
\usepackage{caption}
\usepackage{amssymb}
\usepackage{amsfonts}
\usepackage{mathtools,bm}
\usepackage{booktabs}
\usepackage{xcolor}
\usepackage{cleveref}
\usepackage{algorithm}
\usepackage{algorithmic}
\usepackage{placeins}
\usepackage{flafter}
\title{Spend Bits Where the Renderer Looks: Observability-Guided Rate--Distortion Optimization for Dynamic Gaussian Splatting Compression}
\author{
Simo Zhu$^1$ \quad Hengyu Zhou$^1$ \quad Hao Pan$^1$ \quad
Weikai Chen$^2$\footnotemark[2] \quad Hui Zhang$^1$ \quad Bin Wang$^1$\thanks{Corresponding author: \href{mailto:wangbins@tsinghua.edu.cn}{wangbins@tsinghua.edu.cn}; first author: \href{mailto:zsm23@mails.tsinghua.edu.cn}{zsm23@mails.tsinghua.edu.cn}.} \\
$^1$School of Software, Tsinghua University \quad
$^2$Independent Researcher
}

\newcommand{\authornotes}{%
\begingroup
\renewcommand{\thefootnote}{\fnsymbol{footnote}}%
\footnotetext[2]{This paper solely reflects the author's personal research and is not associated with the author's affiliated institution.}%
\endgroup
}

\newcommand{\method}{ORDO-GS}
\newcommand{\R}{\mathbb{R}}
\newcommand{\E}{\mathbb{E}}
\newcommand{\Render}{\mathcal{R}}

\newcommand{\Dist}{\mathcal{D}}
\newcommand{\Jac}{\mathbf{J}}
\newcommand{\Fisher}{\mathbf{F}}
\newcommand{\tr}{\operatorname{tr}}

\begin{document}

\maketitle
\authornotes

\begin{abstract}
Compressing a trained dynamic Gaussian representation
requires understanding both
how parameter perturbations affect rendered images
and when a primitive's contribution
can be transferred to a persistent substitute.
We introduce \textbf{ORDO-GS}
(\emph{Observability-guided Rate--Distortion Optimization}),
a post-training compression framework informed by
\emph{render-space observability}, a diagnostic measure of the expected
sensitivity of rendered images to parameter perturbations.
Our analysis identifies a pronounced storage--observability mismatch: positions occupy little storage but require high precision to preserve rendering quality, whereas appearance dominates storage and can be compressed more aggressively.
ORDO-GS combines render-aware structural reduction with subsequent attribute-specific compression.
Structural reduction combines reconstruction-aware importance with trajectory compatibility to determine which primitives to retain and which contributions to transfer.
Persistent co-location motivates complementary prune-only
and unified delete--merge reduction branches,
selected by a lightweight no-fine-tuning probe.
For attribute compression, we derive a position-precision prior from a local render-distortion model
and adopt channel-specific compact representations for temporal and appearance attributes.
At matched primitive counts,
ORDO-GS outperforms OMG4 by $0.30$ dB
while reducing storage by $12.6\%$ on N3DV,
and by $0.80$ dB with $2.9\%$ less storage on SelfCap.
ORDO-GS also transfers to Ex4DGS and shared-deformation representations,
including 4DGS and Swift4D, with consistent rate--distortion improvements.
Project page: \url{https://sim233.github.io/ORDO-GS/}.

\end{abstract}

\section{Introduction}
\label{sec:intro}

Building on 3D Gaussian Splatting (3DGS)~\citep{kerbl2023_3dgs},
dynamic representations enable photorealistic reconstruction and
real-time rendering of dynamic scenes
~\citep{wu2024_4dgs,li2024_spacetime,lee2024_ex4dgs,wang2025_freetimegs}.
However, representing geometry, motion, and appearance with large collections
of primitives imposes substantial storage costs.

Existing compressors combine primitive reduction with compact attribute
coding~\citep{lee2024_compact3dgs,fan2024_lightgaussian,chen2024_hac},
while dynamic methods additionally exploit temporal structure
~\citep{li2025_gifstream,hu2025_4dgc,lee2025_rd4dgs,lee2025_omg4}.
However, storage cost does not necessarily reflect rendering sensitivity,
and a primitive's importance does not establish whether its contribution
can be preserved by a substitute.
We introduce ORDO-GS, a post-training compression framework
built on one principle---\emph{spend bits where the renderer looks}. %
We therefore ask
\emph{which parameter changes are visible to the renderer,
and when a primitive's contribution can be transferred
to a persistent substitute.}

Perspective projection makes the effect of positional changes depend
on the viewing direction, while temporal gating and visibility determine
when and where a primitive contributes.
Different appearance coefficients can also have substantially different
effects on rendered images.
We analyze these differences through \emph{render-space observability},
which measures the expected sensitivity of rendered images to parameter perturbations
across views and time.
We use this metric to compare attribute sensitivities
and derive a local model of the distortion caused by position quantization.

Three properties inform our compression design.
\textbf{O1: view-conditioned positional nullspace.}
Distinct 3D positions along a viewing ray share the same projected center.
This projection nullspace motivates assessing candidate substitutes through
their screen-space trajectories across views and time rather than through
3D proximity alone.
\textbf{O2: low-observability temporal parameters.}
Rendered images exhibit low aggregate sensitivity to perturbations
of temporal centers and durations.
\textbf{O3: storage--observability mismatch.}
Higher-order view-dependent appearance accounts for most attribute storage
but contributes little to normalized observability,
whereas positions occupy little storage yet dominate this measure.
These attribute sensitivities motivate preserving position precision
while allocating fewer bits to temporal and appearance attributes.

Informed by these observations, structural reduction combines reconstruction-aware importance with
trajectory compatibility to determine which primitives to retain
and which contributions to transfer.
Persistent co-location motivates prune-only reduction when substitutes
are scarce and delete--merge decimation when they are abundant;
a no-fine-tuning probe selects the branch for each model. We then fine-tune the reduced model under teacher supervision.
After recovery, attribute compression combines a position-precision
prior derived from the render-space distortion model with codec
calibration and compact temporal and appearance representations.

Our contributions are:
\begin{enumerate}
    \item We formulate render-space observability for dynamic Gaussian
    representations and identify a mismatch between attribute storage
    and rendering sensitivity.
    \item We introduce a structural-reduction strategy in which trajectory compatibility informs primitive retention as well as contribution transfer, with model-wise selection between complementary prune-only and delete–merge branches.
    \item We derive an observability-based model of position-quantization distortion, complemented by codec calibration and compact temporal and appearance coding. %
\end{enumerate}

\section{Related Work}
\label{sec:related}

\paragraph{Dynamic Gaussian scene representations.}
Dynamic Gaussian representations use deformation fields~\citep{wu2024_4dgs},
native 4D primitives~\citep{yang2024_realtime4dgs},
or explicit motion trajectories~\citep{li2024_spacetime}.
FreeTimeGS (FTGS)~\citep{wang2025_freetimegs} assigns temporal support
and linear motion to each primitive.
FreeTimeGS++~\citep{lee2026_freetimegspp} improves motion consistency
through gated marginalization and a shared neural velocity field.
Ex4DGS~\citep{lee2024_ex4dgs} interpolates positions and rotations
between keyframes.
Our experiments cover FTGS-family models and Ex4DGS.

\paragraph{Static 3D Gaussian compression.}
Static 3DGS compression reduces both primitive count and attribute cost.
Compact 3DGS~\citep{lee2024_compact3dgs} combines learned masking,
neural appearance, and vector quantization;
LightGaussian~\citep{fan2024_lightgaussian} uses significance pruning,
SH distillation, and quantization; and
EAGLES~\citep{girish2024_eagles} couples pruning with quantized embeddings.
HAC~\citep{chen2024_hac} entropy-codes attributes from hash-grid context,
and LocoGS~\citep{shin2025_locogs} exploits local coherence with
neural fields. Scaffold-GS~\citep{lu2024_scaffoldgs} predicts Gaussian
attributes from anchor features using shared networks.
OMG~\citep{lee2025_omg} reduces both primitive count
and attribute storage, while RDO-Gaussian~\citep{wang2024_rdogaussian}
jointly optimizes pruning and entropy-constrained quantization.

\paragraph{Dynamic Gaussian compression.}
Dynamic compression can be integrated into the representation
or applied after reconstruction.
4DGC~\citep{hu2025_4dgc} compresses motion grids and compensating
Gaussians under rate--distortion supervision;
4DGCPro~\citep{zheng2025_4dgcpro} uses hierarchical representations
and layer-wise rate--distortion training for progressive streaming.
Other approaches exploit feature streams~\citep{li2025_gifstream},
wavelet-transformed trajectories~\citep{lee2025_rd4dgs},
lifespan-aware pruning~\citep{yuan2025_4dgs1k},
or learned entropy models~\citep{liu2026_light4gs}.
Compact representations use deformation fields~\citep{zhang2025_mega},
temporal layers~\citep{xu2026_l4drotor},
static--dynamic decomposition~\citep{wu2025_swift4d},
or anchors~\citep{huang2025_adcgs,cho2026_4dscaffold,ho2026_ted4dgs}.
Frame-wise residuals~\citep{girish2024_queen} and group-of-frames
coding~\citep{zhang2026_dfcgs} support streaming.
OMG4~\citep{lee2025_omg4} is the closest post-training approach,
applying sampling, pruning, and merging sequentially before attribute compression.
\method{} incorporates trajectory compatibility into survivor selection and uses a model-wise probe to choose between prune-only and delete–merge reduction.

\paragraph{Render-space sensitivity and compression.}
Optimal Brain Damage and Optimal Brain Surgeon
use loss curvature for neural-network pruning~\citep{lecun1990_obd,hassibi1993_obs}.
FisherRF~\citep{jiang2024_fisherrf} applies Fisher information to
radiance-field view selection.
PUP 3D-GS~\citep{hanson2025_pup}
approximates reconstruction-error curvature for static pruning.
We analyze render sensitivity across dynamic parameter groups to identify which attributes require high precision and which admit stronger compression. We also derive an analytic position-precision prior from a local render-distortion model.

\section{Preliminaries}
\label{sec:preliminaries}

\paragraph{Dynamic Gaussian rendering.}

Consider a trained dynamic Gaussian representation
$\bm{\Theta}=[\bm{\theta}_1,\ldots,\bm{\theta}_N]$.
At a query $q=(c,t)$, where $c$ denotes the camera and $t$ the time, primitive $i$ has a time-dependent center $\bm{\mu}_i(t)$, covariance $\bm{\Sigma}_i(t)$, opacity $\alpha_i(t)$, and spherical-harmonic (SH) coefficients that produce view-dependent color $\mathbf c_i(\mathbf d_{i,c},t)$. Following 3DGS~\citep{kerbl2023_3dgs}, camera $c$ projects primitive $i$ to a 2D footprint with mean $\mathbf u_{i,q}$ and covariance $\bm{\Sigma}'_{i,q}$. Its opacity at pixel $\mathbf p$ is
\begin{equation}
a_{i,q}(\mathbf p)
=
\alpha_i(t)
\exp\!\left[
-\frac12
(\mathbf p-\mathbf u_{i,q})^\top
\bm{\Sigma}_{i,q}'^{-1}
(\mathbf p-\mathbf u_{i,q})
\right].
\label{eq:pixel_opacity}
\end{equation}
Front-to-back alpha compositing produces
the rendered RGB value $\mathbf I_q(\mathbf p)$
at pixel $\mathbf p$:
\begin{equation}
\mathbf I_q(\mathbf p)
=
\sum_{i\in\mathcal V_q(\mathbf p)}
\mathbf c_{i,q}\,
a_{i,q}(\mathbf p)
\prod_{j<i}
\left(1-a_{j,q}(\mathbf p)\right),
\label{eq:rendering}
\end{equation}
where $\mathcal V_q(\mathbf p)$ is the depth-ordered set of overlapping primitives and $\mathbf c_{i,q}=\mathbf c_i(\mathbf d_{i,c},t)$. We denote the resulting differentiable renderer by
$\mathbf I_q=\Render_q(\bm{\Theta})$.

\paragraph{Duration-based model.}
We instantiate this rendering interface
with the duration-based parameterization
of FreeTimeGS~\citep{wang2025_freetimegs}. For primitive $i$, $\bm{\mu}_i$ denotes its position
at temporal center $\tau_i$,
$\mathbf v_i$ its velocity,
$s_i$ its temporal duration, and $\alpha_i$ its base opacity.
Its time-dependent position and opacity are
\begin{equation}
\bm{\mu}_i(t)
=
\bm{\mu}_i+\mathbf v_i(t-\tau_i),
\qquad
\alpha_i(t)
=
\alpha_i
\exp\!\left[
-\frac{(t-\tau_i)^2}{2s_i^2}
\right].
\label{eq:time_gate}
\end{equation}
Other dynamic representations can be handled similarly
using their native temporal parameterizations,
such as deformation fields or sampled trajectories.

\begin{figure}[!t]
\centering
\includegraphics[width=\textwidth]{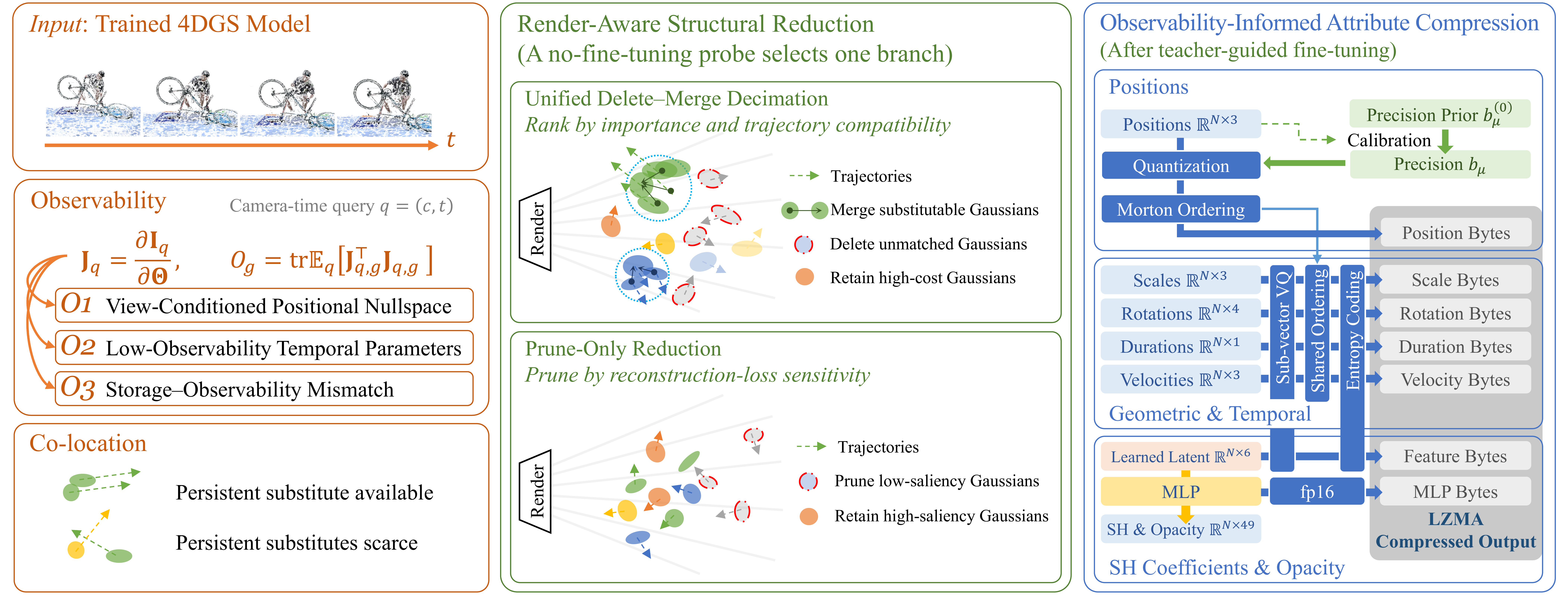}
\caption{\textbf{Overview of \method{}.}
Left: observability motivates attribute coding, while co-location motivates complementary reduction regimes. Middle: a no-fine-tuning probe selects between prune-only and delete--merge reduction. Right: after teacher-guided fine-tuning, the reduced model is encoded using calibrated position precision and compact attribute representations.}
\label{fig:overview}
\end{figure}

\section{Method}
\label{sec:method}

\method{} compresses a trained dynamic Gaussian model through
structural reduction followed by attribute compression (\cref{fig:overview}).
Render-space observability diagnoses attribute sensitivity and informs
attribute-specific coding; the projection analysis motivates multi-view
trajectory matching. Measured position observability enters the local
distortion model that yields the analytic position-precision prior.
Structural reduction combines reconstruction-aware importance with multi-view trajectory compatibility to guide primitive retention and contribution transfer.
After branch selection, we fine-tune the reduced model under teacher supervision before attribute compression.

\begin{table}[!t]
\centering
\small
\caption{Shares (\%) of IQR-scaled render sensitivity
and uncompressed model storage,
averaged over six FTGS base models per dataset.}
\label{tab:group_observability}
\begin{tabular}{lccc}
\toprule
Parameter group & N3DV & SelfCap & Storage (\%) \\
\midrule
Position & 97.6 & 97.0 & 4.7 \\
Time center & 1.80 & 2.81 & 1.6 \\
Velocity & 0.19 & 0.06 & 4.7 \\
Scale/rot./SH$_0$/opacity & 0.39 & 0.18 & 17.2 \\
Duration & $2.9{\times}10^{-3}$ & $4.9{\times}10^{-3}$ & 1.6 \\
Higher-order SH & $7.1{\times}10^{-4}$ & $3.0{\times}10^{-4}$ & 70.3 \\
\bottomrule
\end{tabular}
\end{table}

\subsection{Render-Space Observability and Compression Structure}
\label{sec:observability}

\paragraph{Metric and estimation.}
Let
$\bm{\delta}
=
\widehat{\bm{\Theta}}-\bm{\Theta}$
be a local compression perturbation,
and let
$\Jac_q
=
\partial\mathbf I_q/\partial\bm{\Theta}$
denote the render Jacobian,
with image entries implicitly stacked.
We measure the local render distortion by
\begin{equation}
\Dist(\bm{\delta})
=
\E_q\left[
\left\|\Render_q(\widehat{\bm{\Theta}})
-
\Render_q(\bm{\Theta})\right\|_2^2\right]
=
\bm{\delta}^{\top}\Fisher\bm{\delta}
+
\mathcal O(\|\bm{\delta}\|^3),
\label{eq:distortion_estimate}
\end{equation}
where $\Fisher\coloneqq\E_q[\Jac_q^\top\Jac_q]$
measures how parameter perturbations
propagate to rendered images.
It is the Gauss--Newton metric of the render distortion
and, under independent Gaussian pixel noise,
is proportional to the Fisher information~\citep{martens2020_natural}.
Related render sensitivity has been studied
for radiance-field view selection~\citep{jiang2024_fisherrf}
and static 3DGS pruning~\citep{hanson2025_pup}.
We use render-space observability
to expose the compression structure of dynamic parameter groups.

We summarize the render-space observability
of parameter group $g$
by the trace of its Fisher block.
This trace can be estimated
without constructing either $\Jac_q$ or $\Fisher$.
Let $\Jac_{q,g}$ denote
the columns of $\Jac_q$ associated with group $g$.
For an image-space Rademacher probe $\bm{\xi}$
satisfying $\E[\bm{\xi}\bm{\xi}^{\top}]=\mathbf I$,
Hutchinson's stochastic trace identity~\citep{hutchinson1990} gives
\begin{equation}
O_g
=
\tr(\Fisher_{g,g})
=
\E_{q,\bm{\xi}}
\left[
\left\|
\Jac_{q,g}^{\top}\bm{\xi}
\right\|_2^2
\right].
\label{eq:hutchinson}
\end{equation}
For each query--probe pair,
the product
$\Jac_{q,g}^\top\bm{\xi}$
is obtained by differentiating
$\langle\mathbf I_q,\bm{\xi}\rangle$,
requiring only one backpropagation.
Since no target image or residual enters this estimate,
$O_g$ captures the intrinsic sensitivity
of the trained renderer over the sampled queries.
For the cross-group comparison in \cref{tab:group_observability},
we scale each probed-gradient coordinate
by the empirical interquartile range (IQR) of the corresponding parameter coordinate across primitives
before computing the group energy.
This rescaling is used only for cross-group diagnosis.
Unlike range or standard deviation,
the IQR remains representative under velocity's
max-to-median ratios above $10^3$ in both datasets.

\paragraph{O1: View-Conditioned Positional Nullspace.}
For a 3D point $\mathbf x$ in camera coordinates,
the perspective-projection Jacobian satisfies $\mathbf J_{\pi}\mathbf x=\mathbf 0$.
Thus, displacement along the viewing ray
leaves the projected position unchanged, although its rendered contribution may still change.
This view dependence motivates assessing positional differences between candidate substitutes through their screen-space trajectories across views and time.

\paragraph{O2: Low-Observability Temporal Parameters.}
Temporal center and duration carry little aggregate observability,
motivating low-rate coding of temporal attributes.
Velocity is coded separately as a motion channel
because of its strongly heavy-tailed distribution.

\paragraph{O3: Storage--Observability Mismatch.}
Position carries high observability with little storage,
whereas higher-order SH coefficients
consume most of the model but carry little observability. This mismatch motivates preserving position precision while using a compact shared appearance model.

\subsection{Render-Aware Structural Reduction}
\label{sec:reduction}

Structural reduction must assess both a primitive’s contribution to reconstruction and the availability of compatible substitutes. A primitive can remain important to rendering yet be redundant when another primitive can preserve its contribution.
On the uncompressed teacher, we measure persistent co-location as
$R_{\mathrm{col}}=\sum_i\bar w_i P_i/\sum_i\bar w_i$,
where $\bar w_i$ is primitive $i$'s accumulated squared footprint energy
and $P_i$ %
measures persistent co-location with the most compatible candidate neighbor, weighted by projected footprint energy.
The diagnostic combines temporal co-activity with covariance-aware projected proximity
(\cref{sec:supp_coloc}).
Sparse persistent co-location motivates pruning based on individual reconstruction importance, whereas abundant co-location motivates jointly considering deletion importance and trajectory compatibility. These complementary regimes motivate our prune-only and delete–merge branches; a quick no-fine-tuning probe selects the branch for each model.

\paragraph{Prune-Only Reduction.}

The prune-only branch targets scenes
where persistent substitutes are scarce.
Let $\bm{\vartheta}_i$ collect
the position, opacity, SH$_0$ appearance, scale, and rotation
of primitive $i$.
For query $q$, let
$\ell_q
=
\operatorname{mean}
|\mathbf I_q-\mathbf I_q^{\mathrm{gt}}|$
be the $L_1$ rendering loss
averaged over pixels and color channels.
We rank primitive $i$ by
\begin{equation}
s_i^{\mathrm{prune}}
=
\E_q
\left\|
\nabla_{\bm{\vartheta}_i}
\ell_q
\right\|_2^2.
\label{eq:pruning_score}
\end{equation}
With
$\mathbf g_q
=
\partial\ell_q/
\partial\mathbf I_q$,
the chain rule gives
$\nabla_{\bm{\vartheta}_i}\ell_q
=
\left(
\partial\mathbf I_q/
\partial\bm{\vartheta}_i
\right)^\top
\mathbf g_q$.
\Cref{eq:pruning_score} measures the primitive-wise loss-gradient energy.
A low score indicates that small perturbations of the primitive have little first-order effect on reconstruction loss over the sampled views and times. Squaring before averaging prevents cancellation across queries. We progressively remove low-scoring primitives, with intermediate recovery and score recomputation between reduction rounds.

\paragraph{Unified Delete--Merge Decimation.}

The delete–merge branch incorporates the availability of compatible substitutes into primitive selection.
For primitive $i$ and a deterministic grid $\mathcal Q$
of $24$--$30$ camera--time queries $q=(c,t)$,
let $\mathbf U_{i,q}$ be the normalized screen position
of $\bm{\mu}_i(t)$.
We concatenate these positions into the trajectory feature
$\bm{\Phi}_i=[\mathbf U_{i,q}]_{q\in\mathcal Q}$
and find its nearest trajectory by
\begin{equation}
\begin{aligned}
d_{ij}
&=
\|\bm{\Phi}_i-\bm{\Phi}_j\|_2,
&
j^*(i)
&=
\arg\min_{j\ne i}d_{ij}.
\end{aligned}
\label{eq:trajectory_distance}
\end{equation}
Motivated by O1,
this feature measures multi-view co-movement
through time-varying screen positions.

Let $e_{i,q}$ be the sum of squared RGB residuals
bilinearly sampled at $\mathbf U_{i,q}$.
Here, $V_{i,q}$ is the positive-depth indicator,
and $\sigma_{i,q}$ is the normalized isotropic footprint radius.
We define
\begin{equation}
\begin{gathered}
\delta_i^{\mathrm{delete}}
=
\E_{q\in\mathcal Q}
\left[
V_{i,q}\alpha_i(t)^2\sigma_{i,q}^2e_{i,q}
\right],
\qquad
\delta_i^{\mathrm{merge}}
=
\alpha_i^2
d_{i,j^*(i)}^2,
\\
\mathrm{cost}_i
=
\min\!\left(
\frac{\delta_i^{\mathrm{delete}}}
{\operatorname{mean}_k\delta_k^{\mathrm{delete}}},
\frac{\delta_i^{\mathrm{merge}}}
{\operatorname{mean}_k\delta_k^{\mathrm{merge}}}
\right).
\end{gathered}
\label{eq:decimation_cost}
\end{equation}
The deletion cost approximates residual-weighted footprint energy by treating the residual as locally constant over each footprint. The factor $\alpha_i(t)^2\sigma_{i,q}^2$ accounts for squared opacity and projected area, while $e_{i,q}$ weights this contribution by the local reconstruction error. The merge cost combines trajectory distance with base opacity, assigning low scores to primitives with nearby co-moving candidates. After scene-wise mean normalization, taking the minimum gives a low removal score when either deletion or substitution is favorable under the corresponding cost. We retain the $K$ primitives with the largest $\mathrm{cost}_i$.
The original nearest neighbor may not survive reduction. We therefore recompute the nearest match for each removed primitive within the retained set.
If their trajectory distance is below
$\tau_{\mathrm m}$ times the median nearest-survivor distance,
we transfer its contribution to that survivor; otherwise, we delete it. Within each merge cluster, base opacities are combined by alpha union, while the remaining attributes use base-opacity-weighted aggregation following the rules in \cref{tab:supp_merge_aggregation}.

\paragraph{Branch Selection and Recovery.}

The selection probe runs both branches
to the same number of primitives without fine-tuning.
We select the branch with lower distortion on the probe queries
for the final reduction to $K$ primitives.
Both the branch probe and the position bit-depth search
exclude held-out evaluation cameras,
which are reserved for final evaluation.

We recover the reduced model by fine-tuning through distillation
from the frozen uncompressed teacher.
Interpolated views between randomly sampled pairs of training cameras use teacher renders as targets, whereas training views use the average of teacher renders and ground truth; the two query types are sampled equally.

\subsection{Observability-Informed Attribute Compression}
\label{sec:coding}

\paragraph{Observability-Guided Position Compression.}

Measured position observability yields a precision prior through
the local render-distortion model in \cref{eq:distortion_estimate}.
Let $A_{\mu,k}$ be the range of position coordinate $k$ and
$O_{\mu,k}=\sum_i[\Fisher]_{\mu_{i,k},\mu_{i,k}}$
its aggregate observability, computed from the unscaled metric.
For a common bit depth $b_\mu$, the high-rate uniform quantization
model assumes zero-mean, uncorrelated coordinate errors with variance
$A_{\mu,k}^2 2^{-2b_\mu}/12$~\citep{gersho1992}.
The expected position-induced render distortion $\Dist_\mu$
and the precision required to satisfy
$\E[\Dist_\mu]\leq\varepsilon_\mu$ are approximated by
\begin{equation}
\E[\Dist_\mu]\simeq
\frac{2^{-2b_\mu}}{12}
\sum_{k=1}^{3}O_{\mu,k}A_{\mu,k}^{2},
\qquad
b_\mu^{(0)}=
\left\lceil
\frac12\log_2
\frac{\sum_{k=1}^{3}O_{\mu,k}A_{\mu,k}^{2}}
{12\varepsilon_\mu}
\right\rceil .
\label{eq:position_precision}
\end{equation}
This estimate provides an analytic precision prior.
We calibrate the final bit depth by rendering the quantized model
on training queries and selecting the lowest tested precision
that satisfies the prescribed PSNR tolerance.
The analytic prior predicts the precision requirement, while render-based calibration determines the final bit depth.
Morton ordering and entropy coding reduce the serialized size
without changing the quantized coordinates.
All attribute streams share the same ordering,
avoiding permutation side information.

\paragraph{Compression of Remaining Attributes.}

Consistent with O2,
low-observability temporal centers
use low-precision uniform quantization.
Correlated geometry and motion vectors
use standard sub-vector quantization (SVQ)~\citep{jegou2011_pq}.
The resulting index streams are entropy-coded.
Motivated by O3,
we replace the storage-heavy SH appearance
with compact shared MLP decoders,
which predict SH coefficients and opacity
from positional encodings and 
per-primitive latent codes.
The latents are sub-vector quantized. After teacher-guided fitting, the decoders are evaluated once at load time to recover attributes for the standard Gaussian renderer.

\section{Experiments}
\label{sec:experiments}

\begin{table}[!t]
\begingroup
\centering
\small
\caption{Quantitative comparison on N3DV.
The upper block uses the same FTGS backbone;
the lower block gives values compiled from OMG4
under broader settings~\citep{lee2025_omg4}.
We measure FPS normalized by the FPS of the same uncompressed teacher.
$^\ast$Teacher reproduced by OMG4; our teacher has
PSNR $32.77$ dB and LPIPS $0.0324$.
$^\dagger$excludes Coffee Martini.
K denotes thousands of primitives.}
\label{tab:n3dv_main}
\begin{tabular}{@{}lrrrrr@{}}
\toprule
Method
& PSNR$\uparrow$
& SSIM$\uparrow$
& LPIPS$\downarrow$
& FPS (rel.)$\uparrow$
& Size (MB)$\downarrow$ \\
\midrule
\multicolumn{6}{@{}l}{\emph{FTGS-based models}}\\
FTGS teacher (500K)$^\ast$
& 32.80 & 0.9579 & 0.0398 & $1.00{\times}$ & 64.00 \\
OMG4 (FTGS--L, 284K)
& 32.62 & 0.9562 & 0.0411 & $0.71{\times}$ & 5.87 \\
OMG4 (FTGS--S, 90K)
& 32.22 & 0.9516 & 0.0491 & $0.87{\times}$ & 2.01 \\
\method{}--L (250K)
& 32.70 & 0.9556 & 0.0378 & $1.12{\times}$ & 4.361 \\
\method{}--S (90K)
& 32.52 & 0.9533 & 0.0453
& $1.37{\times}$ & 1.756 \\
\midrule
\multicolumn{6}{@{}l}{\emph{Other backbones or protocols (reported)}}\\
MEGA
& 31.49 & -- & 0.057 & -- & 25.05 \\
GIFStream
& 31.75 & 0.938 & 0.051 & -- & 10.0 \\
ADC-GS--L$^\dagger$
& 31.67 & -- & 0.061 & -- & 6.57 \\
ADC-GS--S$^\dagger$
& 31.41 & -- & 0.066 & -- & 4.04 \\
Real-Time4DGS$^\ast$
& 31.96 & 0.946 & 0.051 & -- & 2087 \\
OMG4 (RT-4DGS)--L
& 31.99 & 0.943 & 0.056 & -- & 5.75 \\
OMG4 (RT-4DGS)--S
& 31.60 & 0.939 & 0.064 & -- & 2.54 \\
\bottomrule
\end{tabular}
\par\endgroup
\medskip
\begingroup
\centering
\small
\caption{SelfCap comparison on the 60-frame scenes
used by FreeTimeGS++~\citep{lee2026_freetimegspp}.}
\label{tab:selfcap_main}
\begin{tabular}{@{}lrrrrr@{}}
\toprule
Method
& PSNR$\uparrow$
& SSIM$\uparrow$
& FPS$\uparrow$
& \#Prim.$\downarrow$
& Size (MB)$\downarrow$ \\
\midrule
GIFStream
& 24.67 & 0.8427 & 118 & 0.91M & 5.77 \\
\midrule
FTGS++ (uncompressed)
& 27.14 & 0.9075 & 194 & 0.50M & 130 \\
OMG4+interp.
& 26.34 & 0.8917 & 187 & 0.25M & 4.74 \\
\method{}
& 27.14 & 0.8982 & 321 & 0.25M & 4.60 \\
\bottomrule
\end{tabular}
\par\endgroup
\end{table}

\subsection{Experimental Setup}

\paragraph{Datasets and protocol.}
\emph{N3DV} contains six synchronized multi-view videos
with the center camera held out for evaluation~\citep{li2022_n3dv}.
On N3DV, we use the FTGS reproduction from
FreeTimeGS++~\citep{lee2026_freetimegspp}, which closely matches the
teacher PSNR reported by OMG4~\citep{lee2025_omg4},
and evaluate at $1352{\times}1014$.
\emph{SelfCap} comprises multi-view captures
with large-amplitude motion~\citep{wang2025_freetimegs}.
Following FreeTimeGS++~\citep{lee2026_freetimegspp},
we evaluate six 60-frame clips at $1920{\times}1080$,
except for the $1080{\times}1080$ bike sequences.
Our re-evaluations use identical held-out views and resolutions
and report three-seed means unless noted.
Evaluation views are excluded from branch and bit-depth selection;
metrics use the decoded representation.

\paragraph{Baselines and metrics.}
We compare directly with OMG4~\citep{lee2025_omg4}
and GIFStream~\citep{li2025_gifstream}; broader comparisons include
Real-Time4DGS~\citep{yang2024_realtime4dgs},
MEGA~\citep{zhang2025_mega}, ADC-GS~\citep{huang2025_adcgs}, and
RD4DGS~\citep{lee2025_rd4dgs} on Ex4DGS~\citep{lee2024_ex4dgs}.
We report PSNR, SSIM~\citep{wang2004_ssim},
LPIPS~\citep{zhang2018_lpips}, primitive count,
serialized size, and speed.
Sizes are decimal MB for the complete LZMA container, including
codebooks, decoder weights, and metadata.
FPS is synchronized batch-one rendering over the held-out sequence
after ten warm-up frames.

\paragraph{Implementation details.}
Experiments use one RTX 4090 and 500K-primitive
FreeTimeGS-family teachers trained for 30K iterations.
We set the merge threshold $\tau_{\mathrm m}=1$.
Reduction recovery uses Adam for 16K iterations
with a $10^{-3}$ initial learning rate under cosine decay and
$0.8L_1+0.2(1-\mathrm{SSIM})$.
Attribute compression uses 12K appearance fitting iterations followed by
6K iterations of joint codebook and decoder refinement.
Position precision is codec-calibrated under a
$0.05$ dB training-view distortion tolerance.
We use 8-bit time centers and SVQ-coded geometry and motion.
The probe and 250K pipeline take about
40 seconds and 20 minutes per scene, respectively.

\begin{figure}[!t]
\centering
\includegraphics[width=\textwidth]{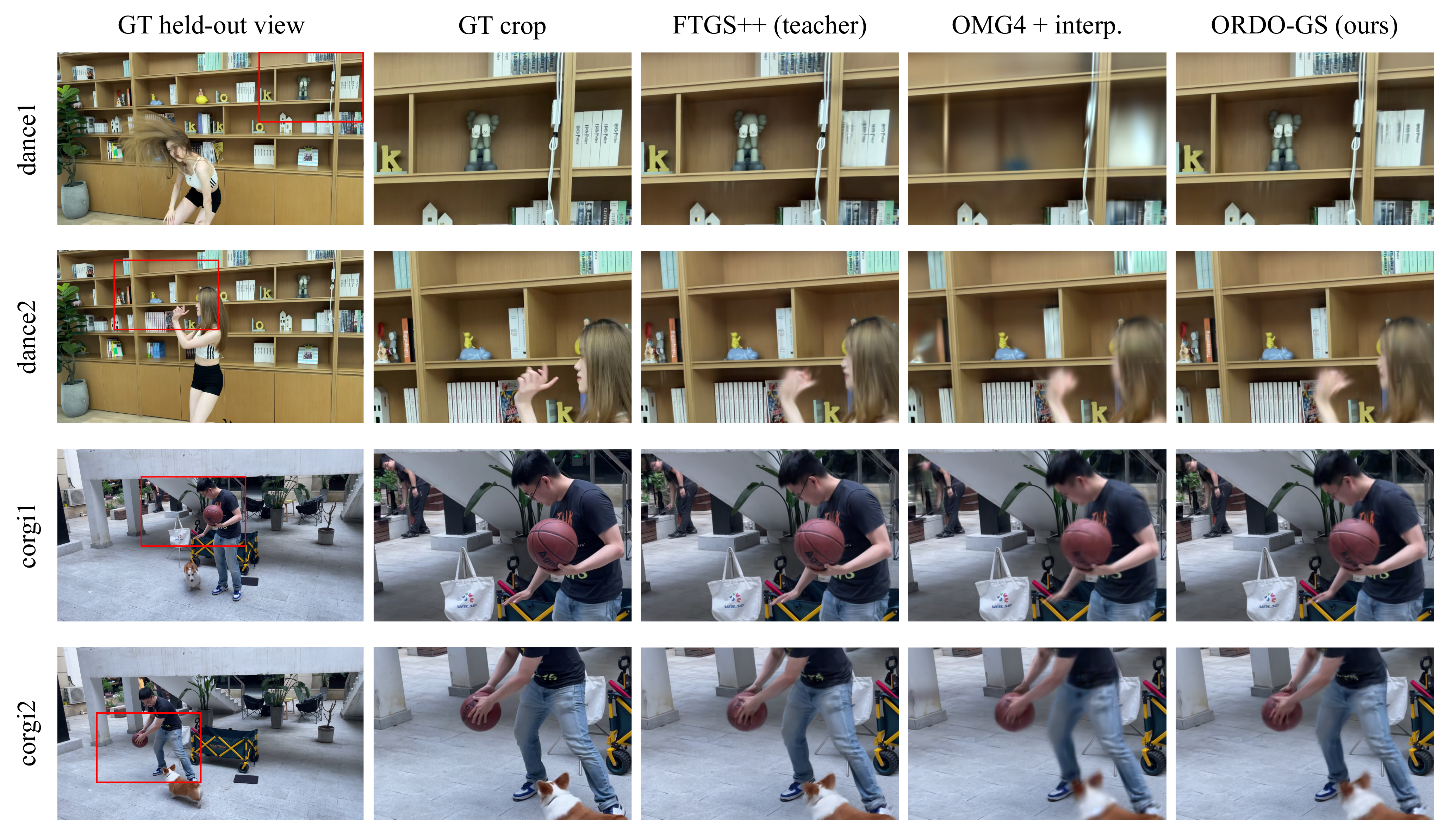}
\caption{Held-out SelfCap comparisons using 500K primitives for the
FTGS++ teacher and 250K for OMG4+interp.\ and \method{}.
The first column marks shared crops. \method{} better preserves
thin structures, object boundaries, and moving foreground details.}
\label{fig:selfcap_qualitative}
\end{figure}

\begin{figure}[!t]
\centering
\includegraphics[width=\textwidth]{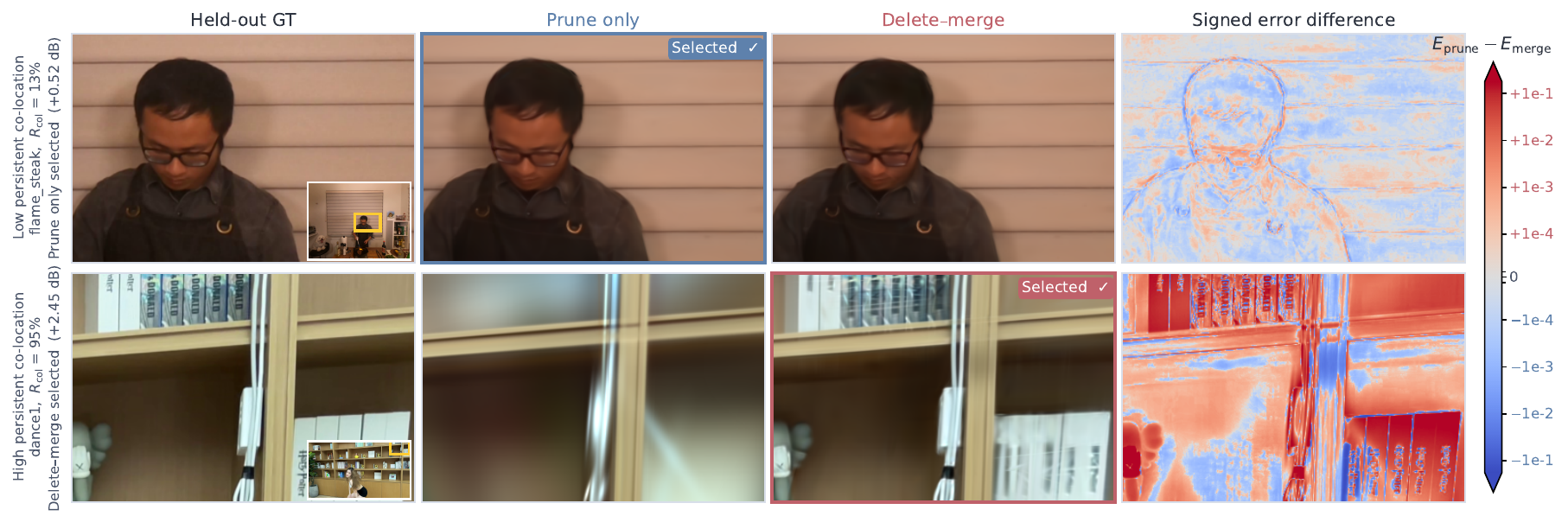}
\caption{Complementary reduction regimes at 250K primitives with
other settings fixed. Prune-only is selected for \emph{flame steak}
(low persistent co-location), and delete--merge for \emph{dance1} (high persistent co-location).
Held-out error maps show $E_{\mathrm{prune}}-E_{\mathrm{merge}}$
(per-pixel RGB MSE): red favors delete--merge and blue favors prune-only,
using a shared symmetric-log scale.}
\label{fig:reduction_regimes}
\end{figure}

\subsection{Quantitative Comparison}

\paragraph{N3DV.}
We use OMG4~\citep{lee2025_omg4}
as the direct FTGS-based baseline,
evaluating its official checkpoints
and converting their sizes to decimal MB.
\Cref{tab:n3dv_main} shows that at the matched 90K count,
\method{} outperforms OMG4-S by $0.30$ dB
with $12.6\%$ less storage and $1.6{\times}$ the rendering throughput;
its 250K model also exceeds the 284K OMG4-L model
by $0.08$ dB with $25.7\%$ less storage.

\paragraph{SelfCap.}
We compare with the FTGS++ teacher~\citep{lee2026_freetimegspp},
OMG4~\citep{lee2025_omg4} at a matched 250K count,
and the best of three GIFStream anchor densities~\citep{li2025_gifstream}.
For a controlled comparison,
\emph{OMG4+interp.} adapts OMG4 to the same teacher, primitive budget,
and 16K-step interpolated-view recovery schedule.
\Cref{tab:selfcap_main} shows that \method{} exceeds OMG4+interp.\
by $0.80$ dB with $2.9\%$ less storage. The largest PSNR gains over
OMG4+interp.\ occur on \emph{dance1} and \emph{dance2}, at $2.55$ and
$1.98$ dB, respectively. \method{} also exceeds the best-PSNR
GIFStream setting by $2.47$ dB with $3.6{\times}$ fewer primitives.
\Cref{fig:selfcap_qualitative} shows corresponding
held-out comparisons on the large-motion sequences.
Structural rate--distortion curves across primitive budgets are provided in \cref{fig:supp_rd_struct}.
Full-sequence quality and temporal error variation are evaluated in \cref{sec:supp_temporal_quality}.

\subsection{Analysis and Ablations}
\label{sec:analysis_ablations}

\begin{table}[!t]
\centering
\small
\caption{Joint ablation of the deletion score
and reduction operator at 90K primitives.
All variants use the same 6K-step recovery schedule.
PSNR is averaged over three seeds.
Footprint denotes the residual-weighted footprint energy cost.}
\label{tab:reduction_ablation}
\begin{tabular}{@{}lrrrr@{}}
\toprule
& \multicolumn{2}{c}{Prune only}
& \multicolumn{2}{c}{Delete--merge} \\
\cmidrule(lr){2-3}\cmidrule(l){4-5}
Scene & Loss-grad. & Footprint & Loss-grad. & Footprint \\
\midrule
cook spinach & \textbf{33.370} & 33.029 & 33.147 & 32.820 \\
corgi1       & 27.122 & 27.118 & 27.164 & \textbf{27.385} \\
dance1       & 22.419 & 26.005 & 22.916 & \textbf{26.739} \\
\bottomrule
\end{tabular}
\end{table}

\begin{table}[!t]
\centering
\small
\caption{Component ablations relative to the full configuration;
$\Delta$ denotes the PSNR difference (ablated minus full).
The uniform-precision variant retains the same Morton ordering
and entropy codec.}
\label{tab:component_ablation}
\resizebox{\textwidth}{!}{%
\begin{tabular}{@{}llcl@{}}
\toprule
Full-design component & Ablated variant & Effect of Ablation & Evaluation \\
\midrule
Probe-based branch selection
& Always prune-only
& $-0.360$ dB & 12 scenes, 250K \\
& Always delete--merge
& $-0.061$ dB & 12 scenes, 250K \\
Interpolated-view recovery
& Training views only
& $-0.216$ dB & SelfCap \\
Teacher-guided recovery
& Ground truth only
& $-0.540$ dB & SelfCap \\
Calibrated position precision
& Uniform 16-bit precision
& $-0.377$ dB; $0.157$ MB smaller & SelfCap \\
Position/time codec
& FP16 streams
& $9.6$--$13.2\%$ larger; $|\Delta|\leq0.07$ dB
& 12 scenes, 250K \\
Shared appearance decoder
& Explicit decoded SH
& $2.08$--$2.33{\times}$ the size; $|\Delta|\leq0.05$ dB
& N3DV \\
\bottomrule
\end{tabular}
}
\end{table}

\paragraph{Reduction branches.}
\Cref{fig:reduction_regimes} illustrates complementary reduction regimes.
At 250K, delete--merge outperforms prune-only by $2.450/1.986$ dB
on \emph{dance1/2}, the two scenes with the highest $R_{\mathrm{col}}$.
At 90K, \cref{tab:reduction_ablation} shows that loss-gradient pruning
performs best on \emph{cook spinach}, whereas footprint-based
delete--merge performs best on \emph{corgi1} and \emph{dance1}.
On \emph{dance1}, footprint scoring improves prune-only PSNR by
$3.59$ dB, and the corresponding delete--merge configuration
provides a further $0.73$ dB gain.
Screen-space trajectories remain within $0.28$ dB of the best
tested merge feature across four SelfCap scenes
(\cref{tab:supp_merge_features}).

\paragraph{Branch selection.}
We test whether branch selection before fine-tuning predicts relative quality after recovery. Across 12 scenes at 250K
primitives, probe-based selection improves mean PSNR by $0.360$ dB over
always using prune-only and by $0.061$ dB over always using delete--merge
(\cref{tab:component_ablation}). Its mean PSNR is only $0.021$ dB below
that obtained by recovering both branches and choosing the better one
for each scene.

\paragraph{Compression.}
Observability-guided precision gains $0.983$ dB on \emph{dance1}
and $0.377$ dB on average across SelfCap
at a $0.157$ MB size increase.
With all non-position attributes fixed, predicted and measured
position-quantization distortions have cross-scene Spearman correlations
of $0.944$--$0.993$ across 12 scenes at six precisions from 12 to 22 bits
(\cref{sec:supp_position_prediction}).
\Cref{tab:component_ablation} also verifies compact position/time
and appearance coding, interpolated views, and teacher guidance.

\subsection{Cross-Representation Transfer}

Under a shared reproduced Ex4DGS~\citep{lee2024_ex4dgs}
teacher and protocol, \method{} gains $0.28$ dB over
OMG4~\citep{lee2025_omg4} with $8.7\%$ less storage
(\cref{tab:ex4dgs_transfer}),
demonstrating portability across dynamic Gaussian representations.
Published RD4DGS results are included for reference.

\begin{table}[!ht]
\centering
\small
\caption{Cross-representation transfer on N3DV.
Ex4DGS and RD4DGS values follow RD4DGS~\citep{lee2025_rd4dgs}
(L1/L6: aggressive/high-fidelity);
OMG4 and \method{} share our reproduced teacher.}
\label{tab:ex4dgs_transfer}
\begin{tabular}{@{}lrr@{}}
\toprule
Method
& PSNR$\uparrow$
& Size (MB)$\downarrow$ \\
\midrule
Ex4DGS               & 32.11 & 115.00 \\
RD4DGS (L6)          & 29.66 & 11.06 \\
RD4DGS (L1)          & 27.04 & 1.26 \\
OMG4 (Ex4DGS)        & 31.57 & 15.42 \\
\method{} (Ex4DGS)   & 31.85 & 14.07 \\
\bottomrule
\end{tabular}
\end{table}

We further evaluate transfer to shared-deformation representations,
4DGS~\citep{wu2024_4dgs} and Swift4D~\citep{wu2025_swift4d}, on N3DV and SelfCap.
Incorporating the deformation field into the rendering function allows the
same observability analysis and reduction criteria to be applied.
\method{} effectively compresses both representations, achieving
$0.23$--$0.85$ dB higher mean PSNR than OMG4+interp.\ with smaller models
at $50\%$ primitive retention (\cref{tab:shared_field_transfer}).
Observability diagnostics and experimental details for these representations
are provided in \cref{sec:supp_shared_fields}.

\begin{table}[!ht]
\centering
\small
\caption{Transfer to shared-deformation representations.
Entries are six-scene mean PSNR (dB) / complete size (MB), including the
shared field. Both methods compress the same teacher models.}
\label{tab:shared_field_transfer}
\begingroup
\begin{tabular}{@{}llrrr@{}}
\toprule
Representation & Dataset & Teacher & OMG4+interp. & \method{} \\
\midrule
4DGS & N3DV & 31.72 / 32.64 & 31.47 / 8.05 & \textbf{31.75 / 8.02} \\
& SelfCap & 25.84 / 65.64 & 25.34 / 8.60 & \textbf{25.95 / 8.54} \\
Swift4D & N3DV & 31.63 / 131.89 & 31.49 / 63.86 & \textbf{31.71 / 63.63} \\
& SelfCap & 26.09 / 262.99 & 25.18 / 16.09 & \textbf{26.03 / 15.10} \\
\bottomrule
\end{tabular}
\endgroup
\end{table}

\section{Conclusion}

We presented \method{}, a post-training framework
for observability-guided rate--distortion optimization
of dynamic Gaussian representations.
Render-space observability characterizes attribute sensitivity and yields an analytic position-precision prior. Structural reduction combines reconstruction importance with trajectory compatibility, while a model-wise probe selects between complementary reduction branches. Together with compact attribute coding, these designs improve rate–distortion trade-offs on N3DV and SelfCap and transfer to Ex4DGS, 4DGS, and Swift4D.
Our reduction scores rely on fixed temporal sampling; adaptive query placement could better cover short-lived primitives and visibility changes.

\section*{AI use statement}
We used Codex and ChatGPT to assist with manuscript drafting
and editing, literature search, and reference checking.
These tools also provided feedback on experimental design
and the interpretation of results.
The authors reviewed the AI-assisted material and take
responsibility for the final content.

\bibliography{ordo_gs}
\bibliographystyle{iclr2027_conference}

\clearpage
\appendix
\setcounter{secnumdepth}{2}
\setcounter{figure}{0}
\setcounter{table}{0}
\setcounter{equation}{0}
\setcounter{algorithm}{0}
\renewcommand{\thefigure}{S\arabic{figure}}
\renewcommand{\thetable}{S\arabic{table}}
\renewcommand{\theequation}{S\arabic{equation}}
\renewcommand{\thealgorithm}{S\arabic{algorithm}}
\renewcommand{\theHfigure}{S\arabic{figure}}
\renewcommand{\theHtable}{S\arabic{table}}
\renewcommand{\theHequation}{S\arabic{equation}}
\renewcommand{\theHalgorithm}{S\arabic{algorithm}}
\section*{Appendix}

This appendix provides the formal definition of persistent co-location,
dataset and evaluation protocols, implementation details, and additional
experimental results.

\section{Persistent Co-Location Diagnosis}
\label{sec:supp_coloc}

\subsection{Purpose and Scope}

Persistent co-location, denoted by $R_{\mathrm{col}}$, characterizes whether
primitives have neighbors that remain spatially close in projection while
active at the same times. We compute this scene-level diagnostic on the
frozen, uncompressed teacher without target images or reconstruction residuals.

\subsection{Definition}

We evaluate the full teacher on a fixed set $\mathcal Q_{\mathrm{col}}$ of $48$
camera--time queries $q=(c,t)$, where $c$ is a training camera and $t$
is a sampled time.  We stride the training cameras by
$\max(1,\lfloor N_c/8\rfloor)$ and the frames by
$\max(1,\lfloor N_f/6\rfloor)$, retaining the first eight cameras and six
times, where $N_c$ and $N_f$ are the training camera and frame counts.  For
each primitive $i$, we compute a candidate set
$\mathcal N_i$ containing its eight nearest other primitives in canonical 3D
space.
The candidate set is computed once and remains fixed across all queries.
All teacher primitives participate in this computation; there is no primitive
subsampling or random seed.

For this diagnosis, we express the projected mean $\mathbf u_{i,q}$ and
covariance $\bm\Sigma'_{i,q}\in\R^{2\times2}$ of primitive $i$ at query $q$
in normalized image coordinates rather than pixel coordinates, using the
elliptical weighted average (EWA) projection used by
3DGS~\citep{kerbl2023_3dgs}.  We define its query weight as
\begin{equation}
\begin{aligned}
w_{i,q}
&=
\alpha_i(t)^2
\sqrt{\det\bm\Sigma'_{i,q}}\,
V_{i,q},\\
V_{i,q}&=\mathbf 1\{z_{i,q}>10^{-2}\},
\end{aligned}
\label{eq:supp_coloc_weight}
\end{equation}
where $\alpha_i(t)$ is the time-gated opacity, $z_{i,q}$ is camera-space
depth, and $V_{i,q}$ is a positive-depth indicator.  Thus, $w_{i,q}$ combines
the squared opacity and projected footprint area of an active primitive without using a
reconstruction residual.

For a candidate pair $(i,j)$, let
$\Delta\mathbf u_{ij,q}=\mathbf u_{i,q}-\mathbf u_{j,q}$.
We measure their projected proximity using the covariance-aware kernel
\begin{equation}
\kappa_{ij,q}
=
\exp\!\left[
-\frac12
\Delta\mathbf u_{ij,q}^{\mathsf T}
(\bm\Sigma'_{i,q}+\bm\Sigma'_{j,q})^{-1}
\Delta\mathbf u_{ij,q}
\right].
\label{eq:supp_coloc_kernel}
\end{equation}
The summed covariance scales the displacement between projected centers
according to the extent and orientation of their footprints.

Using $\epsilon=10^{-9}$ for numerical stability, the directed co-location
score of $i$ with candidate $j$ is
\begin{equation}
\begin{aligned}
P_{i\rightarrow j}
&=
\frac{
\sum_{q\in\mathcal Q_{\mathrm{col}}}
\min(w_{i,q},w_{j,q})\,\kappa_{ij,q}
}{
\sum_{q\in\mathcal Q_{\mathrm{col}}}w_{i,q}+\epsilon
},
\\
P_i&=\max_{j\in\mathcal N_i}P_{i\rightarrow j}.
\end{aligned}
\label{eq:supp_coloc_primitive}
\end{equation}
The scene-level diagnostic is the contribution-weighted mean
\begin{equation}
R_{\mathrm{col}}
=
\frac{
\sum_i \bar w_i P_i
}{
\max(\sum_i \bar w_i,\epsilon)
},
\qquad
\bar w_i=\sum_{q\in\mathcal Q_{\mathrm{col}}}w_{i,q}.
\label{eq:supp_rcol}
\end{equation}
Because $0\leq\kappa_{ij,q}\leq1$ and
$\min(w_{i,q},w_{j,q})\leq w_{i,q}$, both $P_i$ and
$R_{\mathrm{col}}$ lie in $[0,1]$.
$P_i$ summarizes weighted co-location with the best fixed candidate neighbor.
$R_{\mathrm{col}}$ aggregates these scores, emphasizing primitives with
greater accumulated projected footprint energy.

\subsection{Interpretation}

\Cref{eq:supp_coloc_primitive} combines three aspects of persistent
co-location. The kernel $\kappa_{ij,q}$ favors nearby projected centers
relative to their footprint extents. The shared weight
$\min(w_{i,q},w_{j,q})$ emphasizes queries where both primitives are active.
Taking the maximum over $j$ after summing over queries favors one consistent
neighbor across views and time. Together, these terms provide a bounded
proxy for the availability of persistent substitutes.

During decimation, trajectory proximity serves as a geometric proxy for
candidate compatibility: it informs survivor selection and subsequent
matching within the retained set. The scene-level $R_{\mathrm{col}}$
diagnosis motivates the reduction regimes; the no-fine-tuning probe selects
the branch for each model.

\subsection{Empirical Analysis}

\Cref{tab:supp_rcol} reports the deterministic full-model diagnosis for all
twelve scenes under the fixed 48-query protocol.

\begin{table}[t]
\centering
\caption{Persistent co-location on the full 500K teachers for the
SelfCap~\citep{wang2025_freetimegs} and N3DV~\citep{li2022_n3dv} scenes, sorted by
$R_{\mathrm{col}}$.  The diagnosis uses all teacher primitives over a fixed
camera--time grid, without primitive subsampling or randomness.}
\label{tab:supp_rcol}
\begin{tabular}{@{}llr@{}}
\toprule
Scene & Dataset & $R_{\mathrm{col}}$ (\%) \\
\midrule
dance1            & SelfCap & 95.2 \\
dance2            & SelfCap & 41.2 \\
cut roasted beef  & N3DV    & 23.2 \\
bike2             & SelfCap & 21.9 \\
corgi1            & SelfCap & 21.4 \\
bike1             & SelfCap & 19.7 \\
corgi2            & SelfCap & 15.6 \\
flame steak       & N3DV    & 12.6 \\
sear steak        & N3DV    & 12.6 \\
cook spinach      & N3DV    & 10.3 \\
flame salmon      & N3DV    &  3.0 \\
coffee martini    & N3DV    &  0.5 \\
\bottomrule
\end{tabular}
\end{table}

The \emph{dance1} and \emph{dance2} scenes have the highest co-location
scores and show the largest gains from the delete--merge branch over
prune-only reduction (\cref{sec:analysis_ablations}). This agreement supports
the use of persistent co-location to motivate the two reduction regimes.

\section{Dataset and Evaluation Protocols}
\label{sec:supp_datasets}

\subsection{N3DV}

Neural 3D Video (N3DV) contains synchronized multi-view recordings of six
dynamic indoor scenes~\citep{li2022_n3dv}: \emph{coffee martini},
\emph{cook spinach}, \emph{cut roasted beef}, \emph{flame salmon 1},
\emph{flame steak}, and \emph{sear steak}.  We abbreviate
\emph{flame salmon 1} as \emph{flame salmon} below.  We use source frames
$[0,300)$ at 30 fps and follow the official FreeTimeGS++ per-scene camera
configurations, using 17--20 training cameras and holding out camera~0
for evaluation.  Native
$2704\times2028$ images are downsampled by a factor of two to
$1352\times1014$ for both training and evaluation.  We use the same held-out
camera, temporal interval, and resolution for every method in a comparison.

The primary N3DV experiments use the FTGS configuration reproduced in the
FreeTimeGS++ codebase~\citep{lee2026_freetimegspp}, matching the representation
used by the directly comparable OMG4 checkpoints.  The teacher is trained
for 30K iterations and contains 500K primitives.  Cross-representation
experiments use the same N3DV views and frames with the corresponding
Ex4DGS teacher.

\subsection{SelfCap}

We follow the six-clip SelfCap evaluation subset used by
FreeTimeGS++~\citep{lee2026_freetimegspp}: \emph{corgi1}, \emph{corgi2}, \emph{dance1},
\emph{dance2}, \emph{bike1}, and \emph{bike2}.  The labels \emph{dance1}
and \emph{dance2} refer to two intervals from the released \emph{hair}
capture.  Each clip contains 60 consecutive source frames at 60 fps.  The
corgi and hair captures contain 24 synchronized cameras, of which 23 are
used for training; the bike capture contains 22 cameras, of which 21 are
used for training.  The exact temporal intervals, held-out cameras, and
evaluation resolutions are listed in \cref{tab:supp_selfcap_protocol}.

\begin{table}[t]
\centering
\caption{SelfCap evaluation protocol.  Frame intervals are half-open source
frame ranges, and camera indices follow the processed dataset convention.
All non-held-out cameras are used for training.}
\label{tab:supp_selfcap_protocol}
\begin{tabular}{@{}llrrcc@{}}
\toprule
Clip & Capture & Frames & Train cams & Eval. cam & Resolution \\
\midrule
corgi1 & corgi & $[200,260)$     & 23 & 7  & $1920\times1080$ \\
corgi2 & corgi & $[2950,3010)$   & 23 & 7  & $1920\times1080$ \\
dance1 & hair  & $[4120,4180)$   & 23 & 15 & $1920\times1080$ \\
dance2 & hair  & $[5530,5590)$   & 23 & 15 & $1920\times1080$ \\
bike1  & bike  & $[8900,8960)$   & 21 & 9  & $1080\times1080$ \\
bike2  & bike  & $[30020,30080)$ & 21 & 9  & $1080\times1080$ \\
\bottomrule
\end{tabular}
\end{table}

All methods are evaluated on the decoded model over the full held-out
sequence.  No held-out camera enters observability estimation, branch
selection, position-precision calibration, checkpoint selection, or
recovery.  Interpolated-view distillation uses pairs of training cameras.

\subsection{Repeated Runs and Reported Statistics}

Unless explicitly marked as a value quoted from a published paper or an
official released checkpoint, our primary N3DV and SelfCap re-evaluations and
matched controlled comparisons report the arithmetic mean over three runs.
The random seeds control stochastic optimization, view sampling, and
K-means initialization.  The full-model co-location diagnosis in
\cref{sec:supp_coloc} is deterministic and is therefore evaluated once.
When a supplementary ablation uses a different repetition count, its table
caption states that count explicitly.

\section{Implementation Details}
\label{sec:supp_implementation}

\subsection{Environment, Teachers, and Metrics}

Each run uses one NVIDIA RTX 4090 (24 GB), PyTorch 2.9.1, and CUDA 12.8.
The FTGS-family teachers contain 500K primitives with degree-3 SH appearance
and are trained for 30K iterations.  N3DV and SelfCap teachers use the same
image resolution during training and evaluation, as specified in
\cref{sec:supp_datasets}.  We use the author-released FreeTimeGS++ codebase
as a reproducible FTGS-family implementation~\citep{lee2026_freetimegspp}.
N3DV follows its reproduced FTGS configuration, whereas SelfCap uses the
released FreeTimeGS++ configuration with gated marginalization and
motion-guided initialization.  The underlying primitive motion remains
linear in time.  We preserve the released per-scene teacher configurations
rather than retuning them for compression: N3DV uses unbounded duration,
while SelfCap uses a duration cap of one except for \emph{corgi2}, which uses
four.

We compute PSNR from RGB mean-squared error after clamping renders to
$[0,1]$.  SSIM~\citep{wang2004_ssim} and LPIPS~\citep{zhang2018_lpips} are
evaluated per frame and then averaged over the held-out sequence.  All LPIPS
values use the AlexNet backbone.
For our N3DV evaluations, we follow the input convention of the released
OMG4 code: RGB images in $[0,1]$ are passed to LPIPS with
\texttt{normalize=False}.
Storage is reported in decimal MB ($10^6$ bytes) for the complete compressed
model container, including quantized streams, codebooks, entropy-coding
tables, MLP weights, latent codes, and quantization metadata.

\subsection{Query Sampling and Observability Estimation}

Structural reduction uses deterministic camera--time grids with stage-specific
temporal sampling.
For $N_c$ training cameras, we stride the cameras by
$\max(1,\lfloor N_c/4\rfloor)$.
Loss-gradient pruning samples every 15th frame, yielding 20 temporal samples
on N3DV and four on SelfCap.
Delete--merge scoring and trajectory matching instead stride the $N_f$ frames by
$\max(1,\lfloor N_f/6\rfloor)$, producing 24--30 camera--time queries
in our datasets.
For intrinsic observability, we draw one image-space Rademacher probe per
query.  Vector--Jacobian products compute the corresponding
parameter gradients without materializing the render Jacobian.
Only training cameras enter these estimates.  The 48-query co-location grid
is a separate, denser diagnostic protocol described in
\cref{sec:supp_coloc}.

\paragraph{Cross-group normalization and velocity tails.}
For the group-level observability comparison, we multiply each probed
gradient coordinate by the empirical interquartile range of the corresponding
parameter coordinate across primitives before accumulating squared group
energy.  This normalization is used only
to compare heterogeneous parameter groups.  Velocity parameters are strongly
heavy-tailed in both datasets, so range- or standard-deviation
scaling can be dominated by a small number of extreme primitives.  The IQR
characterizes the scale of the distribution body and preserves the
group-level observability pattern across the FTGS and FreeTimeGS++ teachers.
The FreeTimeGS++ teacher configurations exhibit fewer extreme velocity values
than the corresponding FTGS reproductions, while the heavy-tailed structure
and the resulting observability conclusions remain unchanged.

\subsection{Structural Reduction}

\paragraph{Prune-only.}
We apply prune-only reduction progressively.  Each round recomputes the
primitive-wise loss-gradient energy on the deterministic query grid, retains
60\% of the current primitives unless the target count is reached first, and
then recovers the reduced model before the next round.  The score is computed
in the model's native parameterization without the IQR rescaling used only
for the group-level observability diagnosis.

\paragraph{Delete--merge decimation.}
Screen coordinates are normalized by image width and height and clamped
to $[-0.5,1.5]^2$. Nearest trajectories are found by an exact, blockwise
Euclidean search. The deletion and merge costs in
\cref{eq:decimation_cost} are each normalized by their scene-wise mean
before taking their minimum. \Cref{alg:supp_decimation} details survivor
selection and subsequent merge/delete execution, with transfer threshold
$\tau_{\mathrm m}=1$. For a merge cluster $\mathcal G$ containing a
survivor and all primitives assigned to it, let
$o_i$ be primitive $i$'s stored base-opacity logit and let
$\alpha_i=\operatorname{sigmoid}(o_i)$ be its base opacity, clamped to
$[10^{-6},1-10^{-6}]$, and let
$\rho_i=\alpha_i/\sum_{j\in\mathcal G}\alpha_j$.  Cluster attributes are
updated as summarized in \cref{tab:supp_merge_aggregation}, where
$\mathbf q_i$ denotes the stored rotation quaternion.

\begin{table}[t]
\centering
\caption{Attribute aggregation for a merge cluster $\mathcal G$.  Opacity is
composed as an alpha union; all remaining averages use base-opacity weights
$\rho_i$.}
\label{tab:supp_merge_aggregation}
\begin{tabular}{@{}lp{0.62\columnwidth}@{}}
\toprule
Attribute & Cluster update \\
\midrule
Opacity
& $\alpha_{\mathcal G}=1-\prod_{i\in\mathcal G}(1-\alpha_i)$,
stored in logit form \\
Rotation
& $\mathbf q_{\mathcal G}=\operatorname{normalize}
(\sum_{i\in\mathcal G}\rho_i\mathbf q_i)$ \\
Scale
& Weighted mean of the stored log-scales \\
Others
& Weighted arithmetic mean of position, time center, duration, velocity,
marginal gate, and all SH coefficients \\
\bottomrule
\end{tabular}
\end{table}

\paragraph{Branch probe.}
The no-fine-tuning probe compares both branches at half the teacher's
primitive count. The selected branch then reduces the original teacher to
the requested target count. Selection uses a fixed subset of training-camera
queries and takes about 40 seconds per scene on an RTX 4090.

\begin{algorithm}[t]
\caption{Unified delete--merge decimation.}
\label{alg:supp_decimation}
\small
\begin{algorithmic}[1]
\REQUIRE Teacher primitives $\mathcal P=\{\bm\theta_i\}_{i=1}^{N}$,
query grid $\mathcal Q$, target count $K$, transfer threshold $\tau_{\mathrm m}$
\ENSURE Reduced primitive set $\mathcal P_{\mathrm{red}}$
\FOR{each primitive $i$}
  \STATE Construct $\bm\Phi_i=[\mathbf U_{i,q}]_{q\in\mathcal Q}$
  \STATE $j^*(i)\leftarrow\arg\min_{j\ne i}
  \|\bm\Phi_i-\bm\Phi_j\|_2$
  \STATE Compute $\delta_i^{\mathrm{delete}}$ and
  $\delta_i^{\mathrm{merge}}$ as in the main paper
\ENDFOR
\STATE $\hat\delta_i^a\leftarrow
\delta_i^a/\operatorname{mean}_{\ell=1}^{N}\delta_\ell^a$,
$a\in\{\mathrm{delete},\mathrm{merge}\}$
\STATE $\mathrm{cost}_i\leftarrow\min(\hat\delta_i^{\mathrm{delete}},
\hat\delta_i^{\mathrm{merge}})$
\STATE $\mathcal S\leftarrow$ indices of the $K$ largest
$\mathrm{cost}_i$; $\mathcal T\leftarrow\{1,\ldots,N\}\setminus\mathcal S$
\FOR{each removed primitive $i\in\mathcal T$}
  \STATE $j^\dagger(i)\leftarrow\arg\min_{j\in\mathcal S}
  \|\bm\Phi_i-\bm\Phi_j\|_2$
  \STATE $r_i\leftarrow\|\bm\Phi_i-\bm\Phi_{j^\dagger(i)}\|_2$
\ENDFOR
\STATE $r_{\mathrm{med}}\leftarrow
\operatorname{median}_{i\in\mathcal T} r_i$
\FOR{each $i\in\mathcal T$}
  \IF{$r_i<\tau_{\mathrm m}r_{\mathrm{med}}$}
    \STATE Assign $i$ to the merge cluster of survivor $j^\dagger(i)$
  \ELSE
    \STATE Delete $i$
  \ENDIF
\ENDFOR
\STATE Aggregate each survivor cluster using
\cref{tab:supp_merge_aggregation}
\STATE \textbf{return} the updated survivors $\mathcal P_{\mathrm{red}}$
\end{algorithmic}
\end{algorithm}

\subsection{Recovery}

The selected reduced model is fine-tuned for 16K iterations using Adam
($\mathrm{lr}=10^{-3}$, $\epsilon=10^{-15}$), with cosine decay to $5\%$ of
the initial rate and the loss
\begin{equation}
\mathcal L_{\mathrm{rec}}
=0.8\,\mathcal L_1+0.2(1-\mathrm{SSIM}).
\label{eq:supp_recovery_loss}
\end{equation}
Here, $\mathcal L_1$ is the mean absolute RGB reconstruction error.
Training-view and interpolated-view queries alternate in a 1:1 ratio.  A
training view uses
$\tfrac12(\mathbf I^{\mathrm{gt}}+\mathbf I^{\mathrm{teacher}})$ as its target.
For an interpolated view, we interpolate the poses of two training cameras
and use the frozen teacher render as the target.  Recovery changes neither
the primitive count nor the branch decision.

\subsection{Attribute Compression}

\paragraph{Positions and temporal centers.}
Let the reduced model contain $K$ primitives, and let $\mu_{i,k}$ denote
coordinate $k\in\{1,2,3\}$ of primitive $i\in\{1,\ldots,K\}$.  For query
$q$, let
$\mathbf J_q=\partial\mathbf I_q/\partial\bm\Theta$ be the Jacobian of the
rendered image $\mathbf I_q$ with respect to all model parameters
$\bm\Theta$, and define the render-space metric
$\mathbf F=\mathbb E_q[\mathbf J_q^{\mathsf T}\mathbf J_q]$ and its position
block $\mathbf F_{\mu\mu}$.  For each axis, define its range and
aggregate observability as
\begin{equation}
A_{\mu,k}=\max_i\mu_{i,k}-\min_i\mu_{i,k},
\qquad
O_{\mu,k}=\sum_i[\mathbf F]_{\mu_{i,k},\mu_{i,k}}.
\label{eq:supp_position_range_obs}
\end{equation}
We uniformly quantize all three axes with a scene-wise common integer
precision $b_\mu$.  The step on axis $k$ is
$\Delta_k=A_{\mu,k}/(2^{b_\mu}-1)\simeq A_{\mu,k}2^{-b_\mu}$.
Under the standard high-rate model~\citep{gersho1992}, the coordinate error
$\delta_{i,k}=\widehat\mu_{i,k}-\mu_{i,k}$, where $\widehat\mu_{i,k}$ is the
decoded coordinate, is zero-mean with variance
$\Delta_k^2/12$, and errors in different coordinates are uncorrelated.
The expected position-induced render distortion is therefore
\begin{equation}
\mathbb E[\Dist_\mu]
\simeq
\mathbb E[\bm\delta_\mu^{\mathsf T}
\mathbf F_{\mu\mu}\bm\delta_\mu]
\simeq
\frac{2^{-2b_\mu}}{12}
\sum_{k=1}^{3}O_{\mu,k}A_{\mu,k}^{2},
\label{eq:supp_position_distortion}
\end{equation}
where $\bm\delta_\mu$ stacks all position-coordinate errors and $\Dist_\mu$
uses the same query and image normalization as $\mathbf F$.  Requiring
$\mathbb E[\Dist_\mu]\leq\varepsilon_\mu$, where $\varepsilon_\mu$ is the
tolerated position-induced squared render distortion, gives
\begin{equation}
b_\mu^{(0)}=
\left\lceil
\frac12\log_2
\frac{\sum_{k=1}^{3}O_{\mu,k}A_{\mu,k}^{2}}
{12\varepsilon_\mu}
\right\rceil.
\label{eq:supp_position_precision}
\end{equation}
This is the closed-form precision prior used in the main paper.  For codec
calibration, let $m_0$ be the training-view RGB mean-squared error immediately
before position quantization, after geometry/motion vector quantization (VQ),
appearance fitting,
joint refinement, and the FP16 codebook round-trip.  During calibration, only
the positions are quantized; temporal centers remain unchanged.  Position
observability is estimated on this same pre-position-quantization model at six
time points, with one randomly sampled training camera and one image-space
Rademacher probe per time point (six camera--time queries in total).  For an
allowed position-induced PSNR decrease $\eta$, the corresponding incremental
MSE budget is $m_0(10^{\eta/10}-1)$. Under the local linear render model and zero-mean quantization errors, the cross term between the existing reconstruction residual and the quantization-induced image change vanishes in expectation. We therefore express this budget under the
normalization of $\Dist_\mu$ to obtain $\varepsilon_\mu$ and use $\eta=0.05$ dB.

Morton ordering and subsequent entropy coding preserve the quantized coordinates
exactly, so they do not alter \cref{eq:supp_position_distortion}; they
determine the realized byte rate. The analytic estimate $b_\mu^{(0)}$ provides a position-precision prior. We evaluate candidate bit depths on training views and select the lowest tested precision $b_\mu$ that satisfies the position-only PSNR tolerance. 
We measure the quantization distortion of each candidate precision by
rendering three interior training cameras at every sixth frame, giving
150 camera--time queries on N3DV and 30 on SelfCap.
\Cref{tab:supp_position_precision} compares the analytic prior
$b_\mu^{(0)}$ with the codec-calibrated precision $b_\mu$.  Across both
datasets, the prior never exceeds the calibrated precision and is within two
bits in every scene.

\begin{table}[!htbp]
\centering
\caption{Analytic position-precision prior $b_\mu^{(0)}$ from
\cref{eq:supp_position_precision} and codec-calibrated precision $b_\mu$ at
250K primitives.  The $b_\mu^{(0)}$ column reports the modal integer over
three seeds, while $b_\mu$ is identical across all three seeds of every
scene.  On N3DV, $b_\mu^{(0)}$ varies by one bit for \emph{coffee martini}
and \emph{flame steak}, whose continuous estimates lie near integer
boundaries; it is identical across seeds for all other scenes, and on all six
SelfCap scenes.}
\label{tab:supp_position_precision}
\begin{tabular}{@{}lcc@{\qquad}lcc@{}}
\toprule
N3DV scene & $b_\mu^{(0)}$ & $b_\mu$
& SelfCap scene & $b_\mu^{(0)}$ & $b_\mu$ \\
\midrule
coffee martini   & 18 & 18 & corgi1 & 18 & 18 \\
cook spinach     & 15 & 16 & corgi2 & 18 & 18 \\
cut roasted beef & 14 & 16 & dance1 & 19 & 20 \\
flame salmon     & 17 & 18 & dance2 & 19 & 20 \\
flame steak      & 14 & 16 & bike1  & 16 & 16 \\
sear steak       & 14 & 16 & bike2  & 15 & 16 \\
\bottomrule
\end{tabular}
\end{table}

The selected quantized positions determine a Morton order~\citep{morton1966}, which is
shared by all attribute rows and requires no stored permutation.  Temporal
centers use 8-bit uniform quantization and the same row order.

\paragraph{Geometry and motion.}
Scale, rotation, duration, and velocity use sub-vector
quantization~\citep{jegou2011_pq}.  Their respective sub-vector dimensions are
$1,2,1,1$.  SelfCap uses codebook sizes $512,16384,512,512$, whereas
N3DV uses $256,8192,512,512$.  K-means uses five initializations.  Codebooks are
stored in FP16; their index streams are Huffman-coded and included in the
final container.  Evaluation uses the codebooks after the same FP16
round-trip applied during serialization.
For velocity, the learned codebooks adapt to the heavy-tailed distribution,
avoiding a uniform step size determined by a few extreme values.

\paragraph{Appearance and opacity.}
We replace per-primitive SH coefficients and opacity by a 6-D latent code and
three shared decoding heads for DC color, higher-order SH coefficients, and
opacity.  Each decoder uses frequency-encoded canonical positions, two hidden
layers of width 64, and Leaky-ReLU activations.  The
6-D latent is split into 2-D sub-vectors and quantized with 1024-entry
codebooks.  Both appearance-compression stages optimize
$0.8\mathcal L_1+0.2(1-\mathrm{SSIM})$ using Adam with
$\epsilon=10^{-8}$, cosine decay to $5\%$ of the initial learning rate, and
gradient clipping at a global $\ell_2$ norm of $1.0$.  Appearance fitting
uses an initial learning rate of $3\times10^{-3}$ for 12K iterations.  After
VQ assignments are fixed, all codebooks and continuous decoder parameters
are jointly refined at an initial learning rate of $10^{-3}$ for 6K
iterations.  Optimization uses frozen-teacher supervision.  For both N3DV
and SelfCap, checkpoint selection uses PSNR on three interior training
cameras.

\paragraph{Serialization.}
After quantization, every attribute stream is placed in the common Morton row
order.  The complete representation---including position and time streams,
FP16 codebooks, Huffman data, appearance networks, latents, and metadata---is
serialized into a single LZMA-compressed container.  Reported sizes include
all of these components.

The complete 250K compression pipeline, including reduction, recovery, and
attribute compression, takes roughly 20 minutes per scene on one RTX 4090.
\Cref{tab:supp_stage_cost} reports per-stage timings for a
250K run on \emph{corgi2}.

\begin{table}[!htbp]
\centering\small
\begingroup
\caption{Stage timings at 250K primitives on \emph{corgi2} (RTX 4090).
Position calibration includes observability estimation; data loading and
final evaluation are excluded.}
\label{tab:supp_stage_cost}
\begin{tabular}{@{}lrlr@{}}
\toprule
Stage & Time (s) & Stage & Time (s) \\
\midrule
Branch probe & 26.05 & Vector quantization & 138.38 \\
Reduction and recovery & 269.49 & Joint refinement & 169.06 \\
Appearance fitting & 205.06 & Position calibration & 10.05 \\
Serialization & 4.21 & Total & 822.31 \\
\bottomrule
\end{tabular}
\endgroup
\end{table}

\subsection{Rendering Speed and Appearance Baking}

Our appearance decoders are evaluated once when the compressed model is
loaded, and their outputs are baked into explicit Gaussian SH coefficients
and opacities.  Timed inference therefore uses the standard Gaussian renderer
without per-frame MLP decoding.  By contrast, the released OMG4 inference
path used in the N3DV comparison decodes neural appearance during rendering;
this difference, together with the reduced primitive count, contributes to
the higher measured FPS of \method{}.  We measure batch-one rendering on the
held-out camera over the complete sequence after ten warm-up frames, with
CUDA synchronization around each timed frame.  Timing covers rendering only.

\subsection{Controlled OMG4 Comparison}
\label{sec:supp_omg4}

Because no official OMG4 SelfCap checkpoint is available, we construct a
strong, controlled 250K adaptation denoted by \emph{OMG4+interp.} Starting
from the same FTGS++ teacher as \method{}, it applies the SD-Score of
OMG4~\citep{lee2025_omg4} in a budget-controlled progressive reduction and
uses an attribute codec matched to the released FTGS checkpoints.  It then
uses the same 16K-step interpolated-view recovery protocol and random seeds
as \method{}; this additional view supervision improves the baseline over
training-view recovery alone.  We also evaluated adaptations including the
subsequent Gaussian Pruning and Merging stages at their closest attainable
primitive counts.  Across the SelfCap and FTGS settings, the reported
SD-Score configuration gives the highest PSNR among the tested stage
compositions at comparable budgets.  The comparison therefore gives the
OMG4-based baseline its strongest tested operating point while matching the
teacher, recovery supervision, and primitive budget.  The official
OMG4-released N3DV checkpoints are evaluated with
their shipped representation and our common held-out-view metric protocol.
We use its FTGS--L (284K) and FTGS--S (90K) checkpoints for all six scenes,
corresponding to the 5.87 MB / 32.62 dB and 2.01 MB / 32.22 dB anchors,
respectively.

\subsection{Cross-Representation Transfer}

\paragraph{Ex4DGS.}

We operate directly on the native static and dynamic primitive blocks of
Ex4DGS~\citep{lee2024_ex4dgs}.  The branch probe selects prune-only for these
forward-facing models: loss-gradient ranking is applied to both blocks at a
common retention ratio, followed by recovery with the native Ex4DGS renderer.
Positions and motion trajectories use uniform quantization with shared Morton ordering,
while the remaining geometry and explicit SH appearance use sub-vector
quantization before final serialization.  For the controlled comparison in
the main paper, both \method{} and OMG4 use this explicit-appearance coding
protocol.

\begingroup
\paragraph{Shared deformation fields.}
\label{sec:supp_shared_fields}
For 4DGS~\citep{wu2024_4dgs} and Swift4D~\citep{wu2025_swift4d},
let $\bm\theta_i$ denote canonical Gaussian attributes and
$\mathbf a_i(t)$ their deformed attributes at time $t$ under the shared
field $G_{\bm\phi}$. Observability is evaluated through the native
rendering map:
\begin{equation}
\mathbf a_i(t)=G_{\bm\phi}(\bm\theta_i,t),\qquad
\frac{\partial\mathbf I_q}{\partial\bm\theta_i}
=\frac{\partial\mathbf I_q}{\partial\mathbf a_i(t)}
\frac{\partial G_{\bm\phi}(\bm\theta_i,t)}{\partial\bm\theta_i}.
\label{eq:supp_shared_field_chain}
\end{equation}
Structural reduction uses reconstruction scores and projected trajectories
from the native renderer. Contribution transfer preserves the survivor's canonical
position and static/dynamic status. Recovery optimizes retained Gaussian
attributes with the shared field fixed, and the complete compressed model
stores the field once.

Positions remain the most sensitive attribute group in all 24
shared-deformation models, contributing over $99\%$ of IQR-scaled
observability among canonical attributes (motion is encoded by the shared
field rather than FTGS's explicit per-primitive temporal attributes).
The analytic position-precision prior also transfers,
lying within two bits of codec calibration in every model.
The unscaled position metric is used for quantization prediction
(\cref{tab:supp_prediction_factors}).
\endgroup

\begingroup
\Cref{tab:supp_native_metrics} complements the main rate--distortion
comparison with SSIM and LPIPS for 4DGS and Swift4D. In both
representations, \emph{dance1/2} have the highest persistent co-location
among SelfCap scenes. On these scenes, delete--merge achieves
$1.36$--$2.03$ dB higher PSNR than prune-only.
\endgroup

\begin{table}[!htbp]
\centering\small
\begingroup
\caption{Shared-deformation results, averaged over the six scenes of
each dataset. Sizes include the shared field.}
\label{tab:supp_native_metrics}
\begin{tabular}{@{}lllrrrr@{}}
\toprule
Model & Dataset & Method & PSNR & SSIM & LPIPS & MB \\
\midrule
4DGS & N3DV & Teacher & 31.72 & 0.9442 & 0.0534 & 32.64 \\
&& OMG4+interp. & 31.47 & 0.9411 & 0.0567 & 8.05 \\
&& \method{} & 31.75 & 0.9442 & 0.0552 & 8.02 \\
& SelfCap & Teacher & 25.84 & 0.8684 & 0.1407 & 65.64 \\
&& OMG4+interp. & 25.34 & 0.8588 & 0.1619 & 8.60 \\
&& \method{} & 25.95 & 0.8671 & 0.1470 & 8.54 \\
\midrule
Swift4D & N3DV & Teacher & 31.63 & 0.9510 & 0.0416 & 131.89 \\
&& OMG4+interp. & 31.49 & 0.9476 & 0.0442 & 63.86 \\
&& \method{} & 31.71 & 0.9498 & 0.0431 & 63.63 \\
& SelfCap & Teacher & 26.09 & 0.8984 & 0.0836 & 262.99 \\
&& OMG4+interp. & 25.18 & 0.8818 & 0.1136 & 16.09 \\
&& \method{} & 26.03 & 0.8921 & 0.0971 & 15.10 \\
\bottomrule
\end{tabular}
\endgroup
\end{table}

\FloatBarrier
\section{Rate--Distortion Curves}
\label{sec:supp_rd}

\begin{figure}[!t]
\begingroup
\centering
\includegraphics[width=\textwidth]{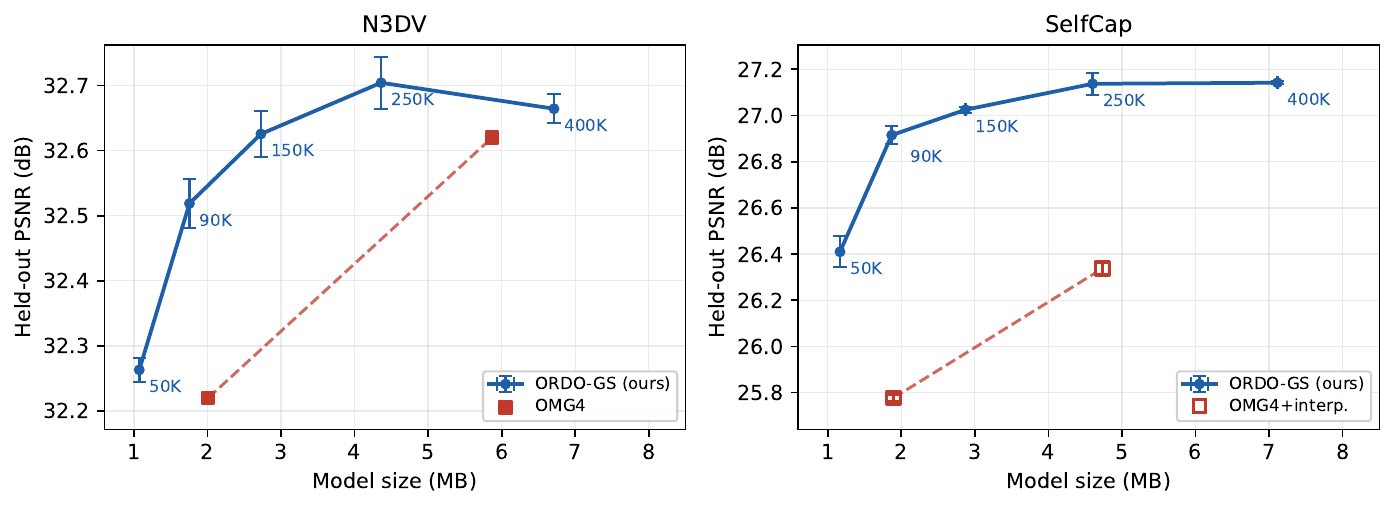}
\caption{Structural rate--distortion curves on N3DV and SelfCap.  For each
target primitive count $K$, we run the complete reduction, recovery, and
attribute-compression pipeline.  \method{} points are three-seed means, with
error bars denoting one standard deviation in held-out PSNR.  The N3DV
baseline markers are the official 90K and 284K OMG4 checkpoints; the SelfCap
markers are three-seed means from the matched 90K and 250K
\emph{OMG4+interp.} runs.  Dashed segments connect the two measured baseline
points only as a visual guide and do not represent evaluated intermediate
configurations.}
\label{fig:supp_rd_struct}
\par\endgroup
\bigskip
\begingroup
\centering
\includegraphics[width=\textwidth]{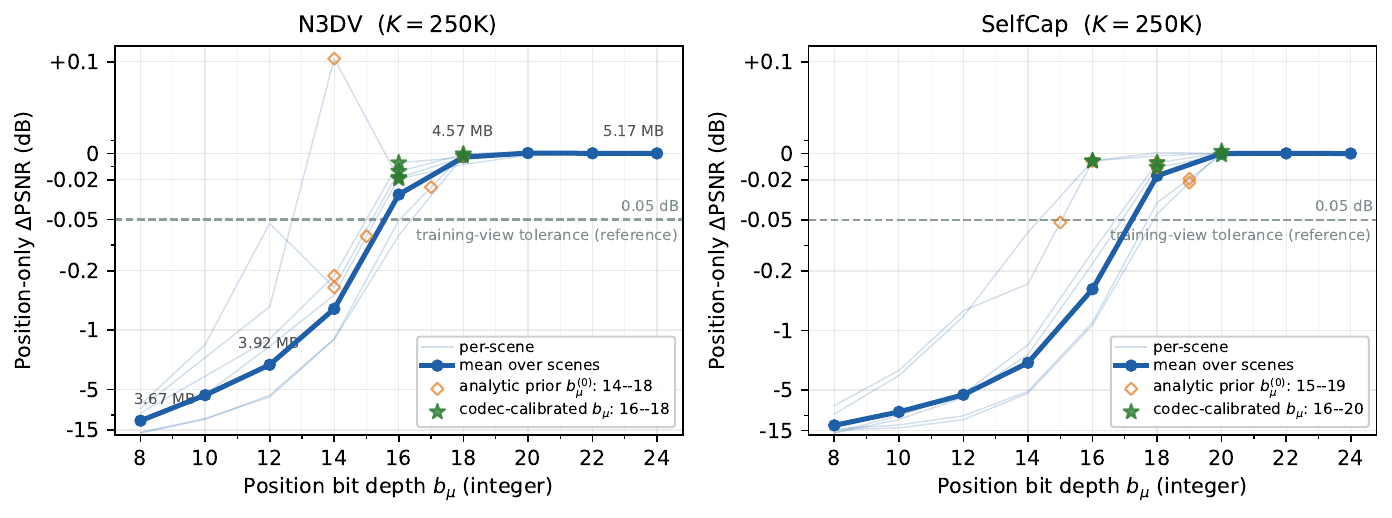}
\caption{Position-codec rate--distortion behavior at 250K primitives.  Thin
curves show individual scenes and thick curves their mean.  The ordinate is
the held-out PSNR change relative to the 24-bit position reference, after
removing the bit-independent temporal-quantization offset, and uses a
symmetric-log scale to resolve the $0.05$ dB operating region.  Orange
diamonds mark the analytic prior $b_\mu^{(0)}$ and green stars the
codec-calibrated precision $b_\mu$ selected using training views.  The dashed
line shows the training-view calibration tolerance only as a visual reference,
not as a held-out selection boundary. Labels in the N3DV panel give mean
model sizes in MB.}
\label{fig:supp_rd_position}
\par\endgroup
\end{figure}

To evaluate the complete rate--distortion behavior, we vary the structural
target $K$ while keeping the recovery, attribute-compression, and
decoded-evaluation protocols fixed.  Every operating point runs the complete
pipeline, is measured from the serialized container, and is evaluated on the
held-out camera.  The resulting curves are shown in
\cref{fig:supp_rd_struct}.

On N3DV, the curve saturates beyond 250K primitives.  Before attribute
compression, the 250K and 400K models have virtually identical PSNR
($32.847$ and $32.848$ dB); the small final variation is introduced during
the fixed-capacity appearance-compression stage rather than structural
reduction, and the final error bars overlap.  At the low-rate end, the 50K
model reaches $32.263$ dB in $1.074$ MB, exceeding the 90K OMG4 operating
point while using substantially less storage.
At the two headline-scale operating points, the three-seed reruns improve on
OMG4 by $0.299$ dB with $12.6\%$ less storage at 90K, and by $0.084$ dB with
$25.7\%$ less storage at 250K versus the 284K OMG4 checkpoint.

\paragraph{Position-codec rate--distortion.}
At 250K primitives, we vary only $b_\mu$ and measure the resulting PSNR
change. In \cref{fig:supp_rd_position}, the analytic prior lies near the
high-fidelity transition; calibration uses training views.

\paragraph{Position-distortion prediction.}
\label{sec:supp_position_prediction}
At 250K primitives and seed 0, we quantize only positions on all twelve
scenes and measure squared render differences against the unquantized
models, matching \cref{eq:supp_position_distortion}.
At $b_\mu\in\{12,14,16,18,20,22\}$, the cross-scene Spearman correlations
are $0.986$, $0.986$, $0.993$, $0.993$, $0.993$, and $0.944$, respectively.
At each scene's selected precision, the measured-to-predicted distortion
ratio ranges from $1.28$ to $3.32$, with a median of $1.62$.
These results support the analytic model as a precision prior, with codec
calibration accounting for deviations in the predicted distortion.
\par

\begin{table}[!htbp]
\centering\small
\begingroup
\caption{Predictor-factor ablation at 16 bits on twelve scenes per
representation. Entries are Spearman correlations between measured
position-quantization render MSE and count/range $N\sum_k A_{\mu,k}^2$,
observability alone $\sum_k O_{\mu,k}$, or the full predictor
$\sum_k O_{\mu,k}A_{\mu,k}^2$. The full predictor gives the highest
correlation for all three representation families.}
\label{tab:supp_prediction_factors}
\begin{tabular}{@{}lrrr@{}}
\toprule
Representation & Count + range & Observability only & Full model \\
\midrule
FTGS family & 0.769 & 0.825 & \textbf{0.993} \\
4DGS & 0.832 & 0.441 & \textbf{0.993} \\
Swift4D & 0.622 & 0.462 & \textbf{0.846} \\
\bottomrule
\end{tabular}
\endgroup
\end{table}

\FloatBarrier
\section{Additional Reduction Analysis}
\label{sec:supp_reduction_analysis}

\paragraph{Branch-probe results.}
At 250K primitives, we repeat the no-fine-tuning probe on a fixed
subset of three interior training cameras.  The probe is deterministic for
this fixed query subset and retains decisive preferences for delete--merge
on \emph{dance1} and \emph{dance2}, with pre-recovery margins of
$2.910$ and $2.564$ dB.

\paragraph{Merge features.}
We compare screen-space trajectories, world-space Fisher features, and
handcrafted world attributes at 250K primitives on \emph{corgi1/2} and
\emph{dance1/2}. Results in \cref{tab:supp_merge_features} use three-seed
mean PSNR after recovery and attribute compression.

\begin{table}[!htbp]
\centering
\small
\caption{Merge-feature comparison across four SelfCap scenes.
The maximum per-scene PSNR gap to the best tested feature is reported;
lower is better.}
\label{tab:supp_merge_features}
\begin{tabular}{@{}lccc@{}}
\toprule
& Screen trajectories & World-space Fisher & Handcrafted attributes \\
\midrule
Maximum gap (dB) & $\mathbf{0.28}$ & $1.62$ & $1.93$ \\
\bottomrule
\end{tabular}
\end{table}

\begingroup
\paragraph{Additional matching attributes.}
Keeping the survivors fixed, we test whether appearance, temporal support,
or projected footprint improves trajectory matching. Trajectory-only
matching gives the highest mean recovered PSNR
among the tested descriptors (\cref{tab:supp_compatibility_followup}).
\par
\endgroup

\begin{table}[!htbp]
\centering\small
\begingroup
\caption{Attribute-augmented matching at 250K after 16K recovery, before
coding. Entries are mean PSNR changes relative to trajectory-only matching
over twelve scenes (single run).}
\label{tab:supp_compatibility_followup}
\begin{tabular}{@{}lr@{}}
\toprule
Added descriptor & $\Delta$PSNR (dB) \\
\midrule
Appearance & $-0.054$ \\
Temporal support & $-0.016$ \\
Projected footprint & $-0.024$ \\
\bottomrule
\end{tabular}
\endgroup
\end{table}

\paragraph{Temporal sampling density for delete--merge reduction.}
\label{sec:supp_decimation_sampling}
We vary only the number of temporal samples used to compute the
residual-weighted deletion scores and screen-space trajectory features
in the delete--merge branch, using nested grids of 6, 12, and 24 time points
with the same training cameras.
Prune-only scoring and probe evaluation queries remain fixed, as do
the sampling protocols for observability estimation, recovery training,
and position calibration.
All variants use 250K primitives, seed 0, 16K recovery iterations,
and 12K appearance-fitting plus 6K joint-refinement iterations.
\Cref{tab:supp_decimation_sampling} reports the decoded delete--merge
models after this complete schedule.
The no-fine-tuning probe selects the same branch at all three densities
for each scene, while denser sampling does not consistently improve
final reconstruction quality. We retain six time points as the default.

\begin{table}[!htbp]
\centering
\small
\caption{Temporal sampling density for delete--merge scoring and trajectory
construction. Entries report final PSNR (dB) / complete container size (MB)
for the delete--merge branch, irrespective of the probe's branch choice.}
\label{tab:supp_decimation_sampling}
\begin{tabular}{@{}lccc@{}}
\toprule
Scene & 6 time points & 12 time points & 24 time points \\
\midrule
dance1 & 27.106 / 4.690 & 27.166 / 4.698 & 27.114 / 4.703 \\
corgi1 & 28.927 / 4.501 & 28.525 / 4.497 & 28.749 / 4.524 \\
flame steak & 34.021 / 4.431 & 34.160 / 4.381 & 34.085 / 4.512 \\
\bottomrule
\end{tabular}
\end{table}

\paragraph{Transfer threshold.}
In a seed-0 sensitivity test at 250K primitives, we sweep
$\tau_{\mathrm m}\in\{0.5,1,2\}$ on \emph{dance1}, \emph{dance2}, and
\emph{corgi1}.  The corresponding mean merge-assignment rates are
$25.9\%$, $50.0\%$, and $77.5\%$, while mean PSNR across the three scenes
spans only $0.051$ dB.  We therefore use the common setting
$\tau_{\mathrm m}=1$, which gives a balanced transfer rule within this stable
range; the survivor set remains governed by the unified decimation cost.

\paragraph{Residual-weighted deletion.}
Removing the local residual from the deletion energy isolates the role of its
error weighting.  In a seed-0 test at 250K primitives across the six SelfCap
scenes, residual weighting improves the PSNR of the unrecovered reduced model
in five scenes and by $0.119$ dB on average.
The common recovery stage subsequently narrows the difference, consistent
with the residual term's role in providing a better initial removal ordering.

\paragraph{Contribution transfer with fixed survivors.}
At 250K primitives and seed 0, we fix the survivors selected by delete--merge
and compare direct deletion of the remaining primitives with contribution
transfer. After the same 16K-step recovery, transfer changes held-out PSNR by
$+0.024$, $-0.028$, $+0.193$, and $+0.011$ dB on \emph{dance1},
\emph{dance2}, \emph{corgi1}, and \emph{flame steak}, respectively.
The complete branch comparison additionally captures differences in scoring
and survivor selection.

\section{Per-Scene Results}
\label{sec:supp_detailed_results}

We report per-scene PSNR and complete serialized size over three seeds
using the same held-out-view protocol as the main comparison
(\cref{tab:supp_n3dv_per_scene,tab:supp_selfcap_per_scene}).
Compressed entries are mean $\pm$ standard deviation; in the mean row,
standard deviations are computed across the run-wise six-scene averages.
\emph{OMG4+interp.} sizes report the corresponding three-seed means.
Sizes are in decimal MB.

\begin{table}[!htbp]
\begingroup
\centering
\caption{Per-scene N3DV results at 250K and 90K primitives.
The larger 90K size variation on \emph{sear steak} arises because different
seeds select adjacent position-precision levels under the same $0.05$ dB
codec-calibration criterion.}
\label{tab:supp_n3dv_per_scene}
\resizebox{\textwidth}{!}{%
\begin{tabular}{@{}lccccc@{}}
\toprule
& Teacher (500K)
& \multicolumn{2}{c}{\method{}--L (250K)}
& \multicolumn{2}{c}{\method{}--S (90K)} \\
\cmidrule(lr){2-2}\cmidrule(lr){3-4}\cmidrule(l){5-6}
Scene & PSNR & PSNR & Size & PSNR & Size \\
\midrule
coffee martini
& 29.594 & $29.460\pm0.117$ & $4.185\pm0.008$
& $29.382\pm0.084$ & $1.668\pm0.001$ \\
cook spinach
& 33.727 & $33.636\pm0.032$ & $4.360\pm0.002$
& $33.380\pm0.023$ & $1.776\pm0.002$ \\
cut roasted beef
& 34.196 & $34.252\pm0.048$ & $4.436\pm0.006$
& $33.826\pm0.076$ & $1.773\pm0.001$ \\
flame salmon
& 30.663 & $30.465\pm0.029$ & $4.237\pm0.005$
& $30.392\pm0.034$ & $1.688\pm0.003$ \\
flame steak
& 34.368 & $34.235\pm0.072$ & $4.499\pm0.002$
& $34.118\pm0.087$ & $1.786\pm0.003$ \\
sear steak
& 34.073 & $34.177\pm0.116$ & $4.449\pm0.010$
& $34.014\pm0.114$ & $1.846\pm0.067$ \\
\midrule
Mean
& 32.770 & $32.704\pm0.040$ & $4.361\pm0.004$
& $32.519\pm0.037$ & $1.756\pm0.012$ \\
\bottomrule
\end{tabular}
}
\par\endgroup
\bigskip
\begingroup
\centering
\caption{Per-scene SelfCap results and matched-count comparisons with
\emph{OMG4+interp.} at 250K and 90K primitives.}
\label{tab:supp_selfcap_per_scene}
\small
\setlength{\tabcolsep}{3.2pt}
\resizebox{\textwidth}{!}{%
\begin{tabular}{@{}lccccccccc@{}}
\toprule
& Teacher
& \multicolumn{2}{c}{\method{}--L (250K)}
& \multicolumn{2}{c}{OMG4+interp. (250K)}
& \multicolumn{2}{c}{\method{}--S (90K)}
& \multicolumn{2}{c}{OMG4+interp. (90K)} \\
\cmidrule(lr){2-2}\cmidrule(lr){3-4}\cmidrule(lr){5-6}
\cmidrule(lr){7-8}\cmidrule(l){9-10}
Scene & PSNR & PSNR & Size & PSNR & Size & PSNR & Size & PSNR & Size \\
\midrule
corgi1
& 29.232 & $28.941\pm0.041$ & $4.471\pm0.006$
& $28.874\pm0.035$ & 4.893
& $28.520\pm0.006$ & $1.798\pm0.001$
& $28.511\pm0.077$ & 1.950 \\
corgi2
& 27.242 & $27.901\pm0.048$ & $4.532\pm0.005$
& $27.693\pm0.057$ & 4.807
& $27.742\pm0.045$ & $1.830\pm0.001$
& $27.598\pm0.097$ & 1.908 \\
dance1
& 27.194 & $27.153\pm0.050$ & $4.798\pm0.007$
& $24.605\pm0.055$ & 4.726
& $26.784\pm0.052$ & $1.971\pm0.001$
& $23.538\pm0.037$ & 1.884 \\
dance2
& 26.227 & $26.093\pm0.002$ & $4.814\pm0.001$
& $24.118\pm0.015$ & 4.723
& $25.735\pm0.056$ & $1.973\pm0.006$
& $22.698\pm0.021$ & 1.878 \\
bike1
& 27.347 & $27.328\pm0.047$ & $4.441\pm0.002$
& $27.279\pm0.036$ & 4.608
& $27.342\pm0.139$ & $1.810\pm0.001$
& $27.153\pm0.063$ & 1.869 \\
bike2
& 25.597 & $25.408\pm0.145$ & $4.550\pm0.003$
& $25.459\pm0.004$ & 4.667
& $25.368\pm0.035$ & $1.839\pm0.000$
& $25.161\pm0.035$ & 1.867 \\
\midrule
Mean
& 27.140 & $27.137\pm0.048$ & $4.601\pm0.003$
& $26.338\pm0.025$ & 4.737
& $26.915\pm0.039$ & $1.870\pm0.001$
& $25.777\pm0.015$ & 1.893 \\
\bottomrule
\end{tabular}
}
\par\endgroup
\end{table}

On N3DV, at 250K and 90K primitives, \method{} remains within $0.066$ and $0.251$ dB
of the 500K teacher while reducing the complete serialized representation to
$4.361$ and $1.756$ MB, respectively.

On SelfCap, at matched 250K and 90K budgets, \method{} improves over
\emph{OMG4+interp.} by $0.799$ and $1.139$ dB while using $2.9\%$ and
$1.2\%$ less storage, respectively.
The largest gains occur on \emph{dance1} and \emph{dance2}, consistent with the advantage of the delete–merge branch in scenes with high persistent co-location.
\par

\FloatBarrier
\section{Temporal Quality}
\label{sec:supp_temporal_quality}

We evaluate all six SelfCap scenes at 250K primitives, using all 60
consecutive frames from the same held-out camera for both methods in each
scene.

Evaluations use restored model states, including the dynamic
residuals in \emph{OMG4+interp.}
For each scene, we compute the mean and 10th percentile of framewise PSNR
against ground truth, and the minimum mean PSNR over all contiguous
six-frame windows. Each statistic is then averaged equally across scenes.

To measure temporal changes in compression error, we define
$\mathbf e_t=\mathbf I_t^{\mathrm{compressed}}-\mathbf I_t^{\mathrm{teacher}}$
and average $|\mathbf e_t-\mathbf e_{t-1}|$ over pixels, color channels,
and all 59 adjacent frame pairs, with RGB values in $[0,1]$.
This measures temporal error variation without motion compensation.
\Cref{tab:supp_temporal_quality} shows higher mean, lower-tail, and
worst-window PSNR for \method{}, alongside slightly higher temporal
error variation.
\par

\begin{table}[!htbp]
\centering
\small
\caption{Temporal quality over complete SelfCap sequences.
Single-run results, averaged over all six scenes.}
\label{tab:supp_temporal_quality}
\begin{tabular}{@{}lrr@{}}
\toprule
Metric & \method{} & OMG4+interp. \\
\midrule
Mean PSNR (dB) $\uparrow$ & 27.077 & 26.337 \\
10th-percentile PSNR (dB) $\uparrow$ & 26.670 & 26.046 \\
Worst six-frame mean PSNR (dB) $\uparrow$ & 26.466 & 25.918 \\
Temporal error variation $\downarrow$ & 0.002837 & 0.002695 \\
\bottomrule
\end{tabular}
\end{table}

\section{Video Comparisons}
\label{sec:supp_video}

The accompanying videos provide synchronized held-out-view comparisons on
\emph{coffee martini} (N3DV) and \emph{corgi1}, \emph{dance1}, and
\emph{dance2} (SelfCap). Each compares ground truth, the uncompressed teacher,
the corresponding OMG4 baseline, and \method{}.

\end{document}